\documentclass[11pt,a4paper]{article}
\usepackage[T1]{fontenc}
\usepackage[utf8]{inputenc}
\usepackage{lmodern}
\usepackage[margin=25mm,headheight=14pt]{geometry}
\usepackage{amsmath,amssymb,amsthm,mathtools}
\usepackage{booktabs,array,tabularx,graphicx}
\usepackage{microtype,xcolor}
\usepackage[numbers,sort&compress]{natbib}
\usepackage{xurl}
\usepackage[unicode,colorlinks=true,linkcolor=blue,citecolor=blue,urlcolor=blue]{hyperref}
\providecommand{\doi}[1]{\href{https://doi.org/#1}{\nolinkurl{#1}}}
\newcommand{\AuthorName}{Sihua Fu}
\newcommand*{\AuthorORCID}{}
\newcommand*{\ContactEmail}{}
\newcommand*{\CodeRepository}{}
\newcommand{\OptionalLine}[2]{\ifx#2\empty\else\\{\small #1 #2}\fi}
\title{Support-Safe Functional Spectra for Gauge-Invariant Language Model Interventions}
\author{\AuthorName\\{\small Shandong Xiehe University}\OptionalLine{ORCID}{\AuthorORCID}\OptionalLine{Contact}{\ContactEmail}\OptionalLine{Code}{\CodeRepository}}
\date{}
\newtheorem{theorem}{Theorem}
\newtheorem{theoremB}{Theorem}

\newtheorem{proposition}[theorem]{Proposition}
\theoremstyle{definition}
\newtheorem{algorithm}{Algorithm}
\theoremstyle{remark}
\newtheorem*{remark}{Remark}
\begin{document}
\maketitle
\begin{abstract}

Which weight directions matter depends on what an intervention is allowed to change. We derive a criterion for reversal under two perturbation budgets. Matching output energy on narrative text reversed the activation-versus-isotropic ranking with interval support in 18 of 18 eligible comparisons across three model families. A spectral pencil restricted to both calibration and task support (Proposition~\ref{prop:5}) beat the difference principal component and a random sixteen-dimensional frame in 18 of 18 comparisons each at a calibration KL of 0.001 nats per prediction. Median response ratios were 3.59 and 10.6. Our jointly optimal local editor, Safe-FSP-Direct (Theorem~\ref{thm:4B}), exceeded Null by 0.204 and 0.172 logits for terminal enhancement and suppression (both adjusted q below 0.0006). At the penultimate block its rank-four median enhancement was 2.7 times that of Null.

Under thirtyfold SwiGLU rescaling, Direct drifted at most 2.24e-13 degrees compared with 58.8 for Null and 75.9 for the Euclidean gradient. Safe-FSP-BatchEdit also preserved its direction to numerical precision. On rescaled SmolLM2, terminal batches of sixteen raised blind perplexity less than all three controls. Moving the same targets to the middle block changed paraphrase hits from 2 to 4 on GPT-2 and from 2 to 1 on SmolLM2 out of 32, at considerable cost. Every positive compression weight raised perplexity over whitening. Sequential refitting improved both perplexity and accuracy in 5 of 6 comparisons at 30\% rank but reduced accuracy in all 6 at 50\%. The seven checkpoints represent only 5 independent training trajectories, limiting two-sided sign tests to p values of at least 0.0625.

\end{abstract}

\section{Introduction}\label{sec:1}

Suppose two analysts want to suppress a behavior in a pretrained language model. Both intervene on exactly the same output projection of a feed-forward network. One allocates a fixed Frobenius norm to every perturbation. The other allows the same root mean square change to the layer output on a reference population. They can identify opposite sets of sensitive directions. Before attributing a function to a direction, it matters what was held fixed, where the direction came from and how it was read out.

This problem has a second, less obvious consequence for intervention design. Dividing task sensitivity by measured background activity rewards directions that are inexpensive on the background. A channel can appear free because a calibration sample never excites it. Whitening may then produce an impressive generalized eigenvalue precisely where the estimate is least credible. Multiplying a nearly zero variance by a positive constant still assigns a nearly zero price. A large score in this regime can coexist with an almost undetectable task response after enforcing a real divergence budget.

We study these issues using signed contrasts between pairs of prompts. Within each pair the correct continuation and its foil trade places. A change in the model's preference for one word across all contexts largely cancels, leaving a more specific question. Did the intervention change how the context distinguishes those continuations? We separate three effects that are often conflated. The root mean square (RMS) change measures sensitivity. An oriented mean measures which way behavior moves. A change in accuracy additionally requires crossing a decision boundary. None of the three is a direct test of factual erasure.

A parameter spectrum, a Fourier decomposition over token positions and the modes of a response operator answer different questions. The first concerns a linear map in chosen coordinates. The second uses the actual order of a sequence. A Fourier index over hidden channels needs a justified ordering. We give a permutation that exchanges two such indices while preserving predictions. We then construct a functional spectral pencil (FSP), a pair of quadratic forms that prices a local response on one population against a cost on another. This construction leads to a support-safe version, Safe-FSP. Its metric places positive weight on training-task activity, and its support test compares two quantities that transform by the same factor under a channel rescaling.

\begin{figure}[htbp]
\centering
\includegraphics[width=\linewidth,height=.655\textheight,keepaspectratio]{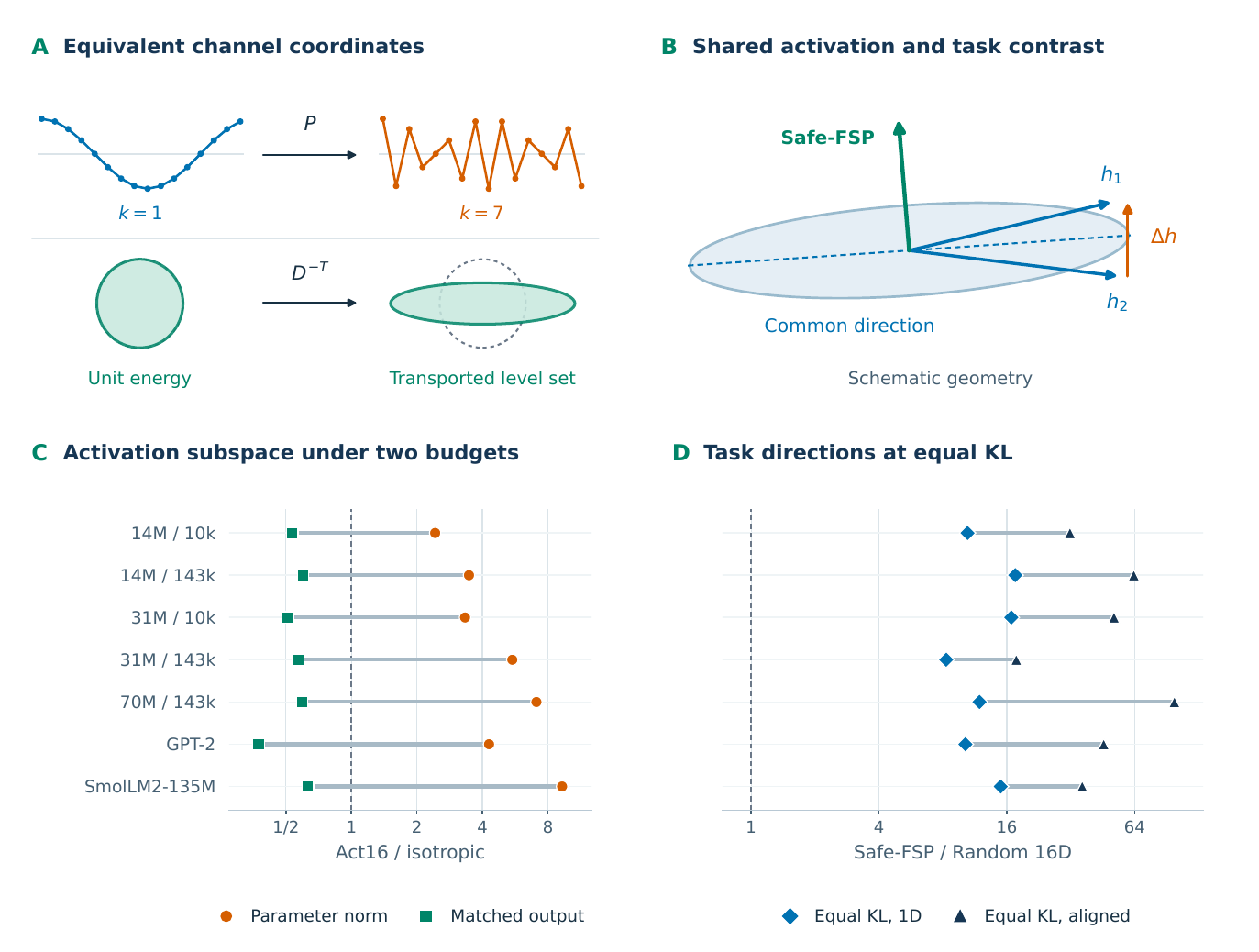}
\caption{Coordinates and budgets. A, a permutation exchanges cosine labels. The green contour tracks a fixed output energy under rescaling. B, a schematic of shared and contrasting activation. C and D show median paired RMS ratios across eligible tasks at each checkpoint. C compares activation PCs with isotropic directions. D compares Safe-FSP with a random subspace at a calibration KL of 0.001 nat per token. Dashed lines mark parity.}
\label{fig:1}
\end{figure}

We ask when a direction chosen by a local derivative survives a finite intervention. First, we give a necessary and sufficient criterion for a reversal under energy matching, then separate the effect of task transfer from cancellation within pairs. Second, we bound the supported spectrum and derive two editors with different objectives. Safe-FSP-Direct chooses both sides of a low-rank update to maximize a signed first-order response. Safe-FSP-BatchEdit fits several target displacements with a common cost for disturbing the background. Both commute with changes of hidden-channel coordinates allowed by the gated block, subject to explicit conditions on ties and support.

We test these predictions on seven pretrained checkpoints spanning Pythia, GPT-2 and SmolLM2. The last family supplies a native SwiGLU network in which to refit editors after a thirtyfold channel rescaling. At fixed context we can check the entire vocabulary distribution. On CounterFact-style requests we can also ask whether a new answer survives a paraphrase and whether neighboring answers change. These tests separate parameterization effects from factual generalization.

Finally, we compare exact preservation of a specified span with a weighted approximation that pays a continuous cost for error in task-sensitive directions. Both use the same factor dimensions as the corresponding rank-matched baselines. Applying them across several layers tests whether a single-layer guarantee survives changes to the very activations on which it was fitted. We evaluate the resulting model on independent text and task prompts, keeping reconstruction error, perplexity and decision accuracy separate.

\section{Defining a spectrum for an intervention}\label{sec:2}

\subsection{The paired task operator}\label{sec:2.1}

Consider a feed-forward projection with input activation \(h\in\mathbb R^m\) and output \(y=Wh+b_o\in\mathbb R^d\). A standard block has \(h=\phi(Ux+b)\). A gated block has \(h=\operatorname{SiLU}(U_gx)\odot(U_ax)\), with biases omitted for clarity. We use a column-vector convention throughout. A shared intervention adds the same \(\Delta W\) to \(W\) at every position. A local diagnostic adds \(\Delta W h\) only at the scored position. The distinction matters whenever a later layer reads the prefix.

On each prompt \(i\), let \(M_i\) be the logit of the correct answer minus that of a specified foil. The two prompts of pair \(p\) exchange answer roles. Averaging their signed margins cancels a context-independent preference for either word. Let \(g_i=\nabla_{y_i}M_i\) be the downstream gradient at the scored position. Define the local paired Jacobian and its second moment on \(n\) pairs by

\begin{equation}\label{eq:paired}
A_p=\frac{g_{p1}h_{p1}^{\top}+g_{p2}h_{p2}^{\top}}{2},
\qquad
S=\frac{1}{nd}\sum_{p=1}^n A_p^\top A_p.
\end{equation}

A rank-one change \(\Delta W=\alpha v u^\top\) with \(\|v\|_2=1\) changes the paired margin to first order by \(\alpha v^\top A_p u\). Here \(u\) reads from the hidden channels and \(v\) writes to the residual stream. If the conditional second moment of \(v\) given \(u\) is \(I_d/d\), the mean squared linear response is \(\alpha^2 u^\top S u\). The sign is already present in each \(g_i\). Subtracting the second gradient again would test a different contrast.

For the matrix \(C\) of calibration activations at all valid token positions, put \(\Sigma_C=C^\top C/L\), where \(L\) is the number of rows. Then \(\alpha^2 u^\top\Sigma_Cu\) equals the average squared norm of the update to \(y\) on these positions. Centering would remove a component that the perturbation actually writes. Let \(\Sigma_T\) denote the analogous second moment over the scored activations of training pairs. In this section \(T\) always refers to training data. Let \(D_C\) and \(D_T\) retain only the diagonal entries of the corresponding moments.

\subsection{Pricing an update on two supports}\label{sec:2.2}

A calibration sample can assign negligible cost to a channel used by the task. Diagonal shrinkage toward the same sample variance still assigns negligible cost to that channel. We retain channels in \(\mathcal J\) and define the restricted generalized eigenproblem

\begin{equation}\label{eq:support}
\mathcal J=\left\{j:c_j+t_j>0,\quad\frac{c_j}{c_j+t_j}\geq\tau\right\},
\qquad c_j=(D_C)_{jj},\quad t_j=(D_T)_{jj},
\end{equation}

\begin{equation}\label{eq:pencil}
B=(1-\gamma)\Sigma_C+\gamma D_C+\beta D_T,
\qquad S u_k=\lambda_k B u_k,\qquad u_j^\top B u_k=\delta_{jk}.
\end{equation}

Here \(0<\gamma\leq1\), \(\beta>0\) and \(0<\tau<1\). Both matrices are restricted to \(\mathcal J\), and the returned covectors vanish outside it. Each retained channel has positive \(c_j\), so \(B\) is positive definite on a nonempty support. With no retained channels we abstain. We call this construction a support-safe functional spectral pencil (Safe-FSP). Safety refers to the cost of supported \emph{training} directions. A finite sample cannot certify protection of arbitrary unseen contexts.

\begin{theorem}[Transport of the supported pencil]\label{thm:1}
For a GELU block let \(G=P\) be a permutation. For SwiGLU let \(G=PD\) with \(D\) positive diagonal, and transform the linear branch by \(G\) and the gating branch by \(P\). In both cases replace \(W\) by \(W G^{-1}\) and transform biases consistently. Support membership follows the permutation. On the corresponding supports,

\begin{equation}\label{eq:transport}
S'=G S G^\top,\qquad B'=G B G^\top,\qquad u_k'=G^{-\top}u_k.
\end{equation}

The generalized eigenvalues and the metric inner products are unchanged. The transported update \(\Delta W'=\Delta W G^{-1}\) preserves every perturbed prediction, including under a shared edit. A repeated eigenvalue identifies an eigenspace. Choosing one vector inside it requires additional information.

If \(4\mid m\) and \(m\geq8\), an index permutation exchanges the cosine frequencies \(1\) and \(m/2-1\). The common fixed space of all permutations is \(\operatorname{span}(e)\) for \(e=\mathbf 1/\sqrt m\). For a uniformly random permutation \(P\) and a unit \(u\) orthogonal to \(e\), using the full unmasked task matrix,

\begin{equation}\label{eq:permutation}
\mathbb E_P[(Pu)^\top S(Pu)]=
\frac{\operatorname{tr}(S)-e^\top S e}{m-1}.
\end{equation}
\end{theorem}

The distinction is operational. Transporting a fixed update leaves its effect unchanged. Rebuilding an update from the same channel indices can exchange the two effects. Reimposing a Euclidean norm after a rescaling can also change the experiment because the transformed parameter norm depends on \(D^{-1}u\). The DC assertion concerns permutations alone.

\section{When sensitivity rankings reverse}\label{sec:3}

\subsection{A directional cost criterion}\label{sec:3.1}

Consider the same library of unit covectors under two amplitude rules. Let \(\mathcal U\) be a candidate law and \(\mathcal I\) an isotropic reference. Set \(s(u)=u^\top S u\) and \(c(u)=u^\top\Sigma_C u\). A fixed Frobenius norm for a unit write gives squared response proportional to \(s\). A common output energy scales each amplitude by \(1/\sqrt{c}\), giving response proportional to \(s/c\). The squared response ratios are

\begin{equation}\label{eq:ratios}
\rho_F^2=\frac{\mathbb E_{\mathcal U}s}{\mathbb E_{\mathcal I}s},
\qquad
\rho_C^2=\frac{\mathbb E_{\mathcal U}[s/c]}{\mathbb E_{\mathcal I}[s/c]}.
\end{equation}

\begin{theorem}[Reversal and paired cancellation]\label{thm:2}
Assume \(c>0\) almost surely and all four expectations are finite and positive. With response-weighted harmonic cost \(c_*(\mathcal D)=\mathbb E_{\mathcal D}s/\mathbb E_{\mathcal D}[s/c]\),

\begin{equation}\label{eq:reversal}
\rho_F>1>\rho_C
\quad\Longleftrightarrow\quad
1<\rho_F^2<\frac{c_*(\mathcal U)}{c_*(\mathcal I)}.
\end{equation}

The criterion in equation~\eqref{eq:reversal} applies to a finite library as well as to a continuous direction distribution. It depends on the association between cost and response within each family. Matching the mean cost of the family can therefore change the conclusion.

For pair means \(\overline{h}_p,\overline{g}_p\) and differences \(\Delta h_p=h_{p1}-h_{p2}\) and \(\Delta g_p=g_{p1}-g_{p2}\), the derivative decomposes exactly as

\begin{equation}\label{eq:cancellation}
A_p=\overline{g}_p\overline{h}_p^\top+\frac14\Delta g_p\Delta h_p^\top.
\end{equation}
\end{theorem}

If the two gradients are opposite, only the difference term remains. When the gradient difference also has constant norm, ordinary principal components of uncentered activation differences maximize the numerator. For a scalar metric on the search subspace, this recovers the leading generalized direction. Anisotropy in the cost or a common gradient component can break the equivalence. A small average gradient can matter when it multiplies a large common activation.

\subsection{Four measurable factors}\label{sec:3.2}

Include each assigned amplitude in \(t=\alpha(u)u\). Average over directions and the evaluation pairs, with equal weights on both prompts. Define calibration energy, task energy, single-prompt response and paired response through

\begin{equation}\label{eq:factors}
\begin{aligned}
C_0^2&=\mathbb E[t^\top\Sigma_Ct],\qquad T^2=\mathbb E[(h_i^\top t)^2],\\
L_1^2&=\mathbb E[\|g_i\|_2^2(h_i^\top t)^2]/d,\qquad L_2^2=\mathbb E[\|A_pt\|_2^2]/d .
\end{aligned}
\end{equation}

The second part of Theorem~\ref{thm:2} is the following factorization, valid for positive denominators,

\begin{equation}\label{eq:decomposition}
L_2=C_0\ \frac{T}{C_0}\ \frac{L_1}{T}\ \frac{L_2}{L_1}.
\end{equation}

Taking candidate-to-reference ratios separates calibration, transfer, single-prompt readout and pairing. The final factor measures cancellation of the two signed responses within each pair. Equal task energy implies equal single-prompt response only if the two families also agree in energy-weighted gradient norm. Consequently a low activation effective rank or a high pair cosine alone cannot determine a reversal. Using the test prompts to equalize task energy is an explanatory oracle. A deployment rule must price its updates on separate data.

\subsection{Downstream propagation and finite changes}\label{sec:3.3}

Let \(\Psi_i\) map the selected projection output to the final answer margin with the other layer inputs fixed. Pulling the final margin gradient back through every subsequent Jacobian gives \(g_i\). For a weight edit shared across positions, the chain rule replaces \(g_i h_i^\top\) by \(\sum_j g_{ij}h_{ij}^\top\), where \(g_{ij}\) denotes the derivative with respect to position \(j\). This includes routes through later attention. In the last feed-forward block only the scored position contributes to its own margin when the remaining readout is position-wise. At earlier layers fitting the local operator and applying a shared edit is a transfer experiment.

\begin{theorem}[Finite symmetric response]\label{thm:3}
For a fixed covector \(u\), let \(R_{\mathrm{sym}}^2\) average the squared finite change of paired margins over pairs, both signs and isotropic unit writes. Suppose the first three directional derivatives of each \(\Psi_i\) along both local intervention segments are bounded in magnitude by \(G_1,G_2,G_3\) in the unit write direction. Then

\begin{equation}\label{eq:finite}
\left| R_{\mathrm{sym}}^2-\alpha^2 u^\top S u\right|
\leq \alpha^4\left(\frac{G_2^2}{4}+\frac{G_1G_3}{3}\right)
\mathbb E_i[(u^\top h_i)^4].
\end{equation}
\end{theorem}

For a finite write library, use the corresponding empirical linear term. The same Taylor argument applies to a joint change at all positions using the joint directional derivatives and the norm of the stacked perturbation. The local fourth moment cannot simply be reused for that experiment. The sign average removes an odd cross term. It supplies no fourth-order guarantee for a directed edit of one sign.

\section{Fitting, editing and protecting a projection}\label{sec:4}

\subsection{What a mode optimizes}\label{sec:4.1}

\begin{theorem}[Variational optimum and directed write]\label{thm:4}
On the retained support, order the generalized eigenvalues from largest to smallest. For \(r\) metric-orthonormal covectors collected in \(U_r\),

\begin{equation}\label{eq:variational}
\max_{U_r^\top B U_r=I_r}\operatorname{tr}(U_r^\top S U_r)=\sum_{k=1}^r\lambda_k.
\end{equation}

A gap after mode \(r\) identifies the maximizing subspace \citep{ref65}. This is the equal-allocation optimum for independent, mean-zero isotropic unit writes under a regularized output-energy budget. If allocation is free, a single leading mode attains the optimum.

For a fixed input mode, let \(\overline{A}=n^{-1}\sum_p A_p\). The unit write that maximizes the signed mean training derivative is

\begin{equation}\label{eq:alignment}
v_k=\frac{\overline{A} u_k}{\|\overline{A} u_k\|_2},\qquad \overline{A} u_k\ne0 .
\end{equation}
\end{theorem}

Changing the sign in equation~\eqref{eq:alignment} suppresses the derivative. If the vector vanishes there is no preferred signed direction. Metric normalization makes simultaneous equal-amplitude writes comparable. For simple modes the sign ambiguity in \(u_k\) cancels in \(v_k u_k^\top\). At a tie, a basis-dependent signed rule needs its own transport convention. Maximizing mean square for a fixed \(u\) would instead use the leading eigenvector of \(\mathbb E_p[(A_pu)(A_pu)^\top]\). Neither conditional optimum guarantees the best joint direction under a predictive divergence constraint.

A signed objective can also select the reads. Let \(\|E\|_B^2=\operatorname{tr}(EBE^\top)\), write \([Z]_r\) for a best approximation of rank at most \(r\) in Frobenius norm and use symmetric matrix square roots. Work on the support of Section~\ref{sec:2.2}, extending updates by zero on excluded channels.

\begin{theoremB}[Jointly optimal directed and batch editing under a change of gauge]\label{thm:4B}
Let \(B\) be positive definite on this support. For \(\epsilon>0\), \(r\geq1\) and \(Z=\overline{A}B^{-1/2}\ne0\), Safe-FSP-Direct attains

\begin{equation}\label{eq:direct}
\max_{\|E\|_B\leq\epsilon,\ \mathrm{rank}(E)\leq r}
\langle\overline{A},E\rangle_F=\epsilon\|[Z]_r\|_F,
\qquad
E_*=\epsilon\frac{[Z]_r}{\|[Z]_r\|_F}B^{-1/2}.
\end{equation}

The solution in equation~\eqref{eq:direct} is unique when the truncation retains all nonzero singular values or a gap separates the last retained value from the first discarded one. A positive tie across the cutoff admits multiple optima. If \(Z=0\), every feasible edit achieves zero. Dropping the normalizing factor specifies a ray whose cost generally differs from the stated budget. We use the ray when calibrating a finite dose.

For Safe-FSP-BatchEdit, place \(K\) edit activations in the columns of \(H\) and desired residual displacements in \(\Delta Y\). Use \(HH^\top/K\) as the task moment when constructing the support and \(B\). For \(\lambda>0\) the unique minimizer of

\begin{equation}\label{eq:batch}
\|EH-\Delta Y\|_F^2+\lambda\|E\|_B^2
\qquad\text{is}\qquad
E_*=\Delta YH^\top(HH^\top+\lambda B)^{-1}.
\end{equation}

Under Theorem~\ref{thm:1}, hold the residual targets and scalar hyperparameters fixed. In either problem the solution set transforms by \(E\mapsto EG^{-1}\). For unique solutions this gives \(E_*'=E_*G^{-1}\) and identical edited predictions. A tie requires a consistent choice on both sides. The batch formula in equation~\eqref{eq:batch} needs no independence of keys. It permits correlated or contradictory requests, in which case some targets can be missed.
\end{theoremB}

\begin{remark}
These optimizers answer different questions. Theorem~\ref{thm:4} selects sensitivity, while Direct selects alignment across pairs. Their input operators differ by a positive semidefinite term,

\begin{equation}\label{eq:variance}
dS-\overline{A}^{\top}\overline{A}
=\frac1n\sum_p(A_p-\overline{A})^\top(A_p-\overline{A}).
\end{equation}

Two opposite derivatives can exhibit large sensitivity and zero mean. BatchEdit instead fits specified displacements. Rescaling all such targets multiplies its solution by the same scalar. None of these training objectives optimizes held-out accuracy at a finite KL budget.

\end{remark}

\subsection{Finite divergence and task support}\label{sec:4.2}

Let \(p_i\) and \(p_i(a)\) be the baseline and edited predictive distributions at a fixed general-text prefix, for an edit path \(W+aE\). Let \(J_i\) be the derivative of its vocabulary logits with respect to \(a\) at zero. With smooth logits, the forward divergence in nats per prediction satisfies

\begin{equation}\label{eq:fisher}
\begin{aligned}
K(a)&=\mathbb E_i D_{\mathrm{KL}}\big(p_i,p_i(a)\big)
=\frac{a^2}{2}\mathcal I_E+O(|a|^3),\\
\mathcal I_E&=\mathbb E_i J_i^\top\big(\operatorname{diag}(p_i)-p_i p_i^\top\big)J_i .
\end{aligned}
\end{equation}

The Fisher coefficient includes downstream transformations and token probabilities. The local layer cost omits both. If \(\mathcal I_E>0\), a small positive target \(k\) admits a local positive solution \(a=\sqrt{2k/\mathcal I_E}+O(k)\). A finite dose requires direct evaluation. The root depends on the prediction population and the sign. Fixed-prefix KL, corpus perplexity and unrelated-task accuracy answer different questions. A bound on the first gives no zero-loss guarantee on either of the others.

\begin{proposition}[Support failure and a finite ceiling]\label{prop:5}
Write \(B_0=\Sigma_C+\delta D_C\) for \(\delta>0\). Consider a sequence of problems where some \(c_j\) tends to zero through positive values and \(S_{jj}\) stays bounded away from zero. The largest Rayleigh quotient of the naive pencil diverges at least as fast as \(S_{jj}/[(1+\delta)c_j]\). A rank-deficient calibration matrix alone does not imply this failure.

For the supported pencil, suppose all training gradients have norm at most \(G_1\). If \(q\) retained coordinates have positive task energy, then

\begin{equation}\label{eq:ceiling}
\lambda_{\max}
\leq\sum_{j\in\mathcal J}\frac{S_{jj}}{\gamma c_j+\beta t_j}
\leq\frac{qG_1^2}{d\big(\beta+\gamma\tau/(1-\tau)\big)}.
\end{equation}
\end{proposition}

The bound in equation~\eqref{eq:ceiling} holds for any number of calibration tokens. It does not require a full-rank sample covariance. A divergent training quotient need not cause an infinite test divergence. The latter also depends on the selected amplitude, deployment activations and downstream readout. Conversely, finite eigenvalues need not imply small numerical residuals. Both residuals and finite edits require measurement.

\subsection{A reproducible construction}\label{sec:4.3}

\begin{algorithm}[Support-safe mode selection and use]\label{alg:1}

\begin{enumerate}

\item
  Hold out complete template families. For each training pair stack activations and gradients into two-row matrices \(H_p,G_p\). Retain the supported coordinates. Stack \(F_p=(G_pG_p^\top)^{1/2}H_p/(2\sqrt{nd})\) to obtain \(F^\top F=S\).
\item
  For each candidate cost, solve the restricted problem in diagonally standardized coordinates. A whitened singular-value decomposition or a reduced solve on \(FB^{-1}F^\top\) yields the positive modes. Check the eigen-equations in standardized and original coordinates.
\item
  Select the cost on validation families and separate background text. Refit on the outer training pairs. Keep the held-out task labels out of tuning, sign choice and fitting.
\item
  For directed editing form \(E=\sum_{k=1}^r v_k u_k^\top\) and apply the chosen sign. Bracket the empirical divergence target along the resulting ray, then refine the scalar root. A root on one population need not meet the same budget on another.
\item
  For rank reduction preserve a selected input span in whitened coordinates, then use the remaining rank for the background reconstruction. Compare methods using the same total rank.
\end{enumerate}
\end{algorithm}

Let the positive-definite compression moment be \(C_w=LL^\top\) and define \(Y=WL\). The background error of a candidate matrix \(\widehat W\) is \(\|Y-\widehat W L\|_F^2\). Let \(P_r\) project onto the span of \(L^\top U_r\). A split rank budget \(K\) yields

\begin{equation}\label{eq:protect}
\widehat W=\big(Y P_r+[Y(I-P_r)]_{K-r}\big)L^{-1}.
\end{equation}

This construction preserves \(\widehat W C_w U_r=W C_w U_r\). The equality concerns the image of a specified linear span within one layer. An actual prompt can excite other directions. Compressing several layers can also change what reaches a protected layer. The relevant deployment test therefore uses the shared modified weights and recomputes the affected sequence.

\subsection{A soft alternative at the same rank}\label{sec:4.4}

A hard constraint reserves rank even when the retained directions explain little of the reconstruction error. FSP-Weighted SVD instead measures the residual \(D=W-X\) with the sum of a background moment and the paired response operator. Write \(\mathcal L_N(X)=\operatorname{tr}(DND^\top)\) for any positive semidefinite \(N\). For \(\alpha\geq0\) put \(M=\Sigma_C+\alpha S\). If \(M\) is positive definite then

\begin{equation}\label{eq:weighted}
\min_{\mathrm{rank}(X)\leq K}\big(\mathcal L_{\Sigma_C}(X)+\alpha\mathcal L_S(X)\big)
=\sum_{j>K}\sigma_j^2(WM^{1/2}),
\qquad
X_\alpha=[WM^{1/2}]_K M^{-1/2}.
\end{equation}

Equivalently, \(X_\alpha=QQ^\top W\) for a leading \(K\)-dimensional orthonormal eigenspace basis \(Q\) of \(WMW^\top\). This form also works for singular moments. The penalty \(\mathcal L_S\) averages \(\|D A_p^\top\|_F^2/d\) over pairs. It controls reconstruction along task-sensitive input directions. The squared margin derivative would involve \(\langle D,A_p\rangle_F^2\) and can order candidates differently.

To keep the weight comparable across layers and channel coordinates, set \(z_j=c_j+S_{jj}\) and compute

\begin{equation}\label{eq:standardization}
\alpha=\mu\frac{\sum_{j:z_j>0}c_j/z_j}{\sum_{j:z_j>0}S_{jj}/z_j}.
\end{equation}

In equation~\eqref{eq:standardization}, we take \(\alpha=0\) for a zero task moment. Each fraction is unchanged up to permutation under \(G=PD\), so \(M'=GMG^\top\) and \(W'M'W'^\top=WMW^\top\). With the same output projector, \(X_\alpha'=X_\alpha G^{-1}\). A raw trace ratio can change under diagonal scaling. Appendix~\ref{sec:A.8} gives the approximation proof, a tradeoff bound and an example. The guarantees apply separately to each projection at its own calibration inputs.

\section{Experimental protocol}\label{sec:5}

\subsection{What constitutes a replication?}\label{sec:5.1}

The evaluation covers two checkpoints each from Pythia-14M and Pythia-31M (steps 10,000 and 143,000), final Pythia-70M, GPT-2 small and SmolLM2-135M. This gives five training trajectories across three model families. A cell is a checkpoint and a task. The two observations from the same training run are dependent. The controlled gated adaptation in Appendix~\ref{sec:B} supplies no additional trajectory.

\begin{table}[htbp]
\centering
\caption{Forced-choice accuracy (\%) on the complete panels. Stars indicate accuracy below 70\% before rounding. Pass counts eligible tasks. Tokens and perplexity refer to next-token predictions on the independent general passages. Tokenizers differ.}
\label{tab:1}
\footnotesize\setlength{\tabcolsep}{3pt}
\begin{tabular*}{\linewidth}{@{\extracolsep{\fill}}lrrrrrr@{}}
\toprule
Checkpoint & Agree & Facts & Copy & Pass & Tokens & PPL \\
\midrule
14M early & 90.6 & 67.2 * & 91.0 & 2 & 3343 & 133.2 \\
14M final & 87.5 & 67.6 * & 95.7 & 2 & 3343 & 116.7 \\
31M early & 91.4 & 73.8 & 86.3 & 3 & 3343 & 101.3 \\
31M final & 89.5 & 73.0 & 80.9 & 3 & 3343 & 88.06 \\
70M final & 98.0 & 73.8 & 65.6 * & 2 & 3343 & 70.64 \\
GPT-2 & 96.9 & 81.6 & 94.1 & 3 & 3315 & 52.49 \\
SmolLM2 & 99.2 & 91.0 & 85.2 & 3 & 3332 & 36.68 \\
\bottomrule
\end{tabular*}
\end{table}

A task comprises eight template families of sixteen prompt pairs. Subject agreement and related grammatical contrasts range from simple subjects to intervening phrases and reflexives. Factual contrasts cover capitals, locations, elements, continents, opposites, languages, everyday science and the calendar. Retrieval probes use eight formats with a delimited value at four prescribed offsets. The paired score compares two possible continuations. It tests discrimination within a fixed choice set. A separate experiment uses the winner over the entire vocabulary.

Each continuation must be one token, including its leading space, and concatenation must preserve the prompt encoding. Two factual pairs fail the original SmolLM2 check. We use substitutions for those two pairs only, involving Cuba's capital and particle charge. No model response enters these replacements. The common-item analysis excludes both pairs for every model and keeps all eight families in each task. It rescores the fixed out-of-fold predictions, so a replacement can still occur on a training fold. We archive the original item eligibility and the three public prompt panels.

Four outer folds each hold out two families. The next fold in cyclic order supplies validation examples for inner selection, leaving four families to fit the candidates. After selection we fit on all six outer training families. Test labels play no role in estimating their own direction. We report the baseline, budget and steering experiments for all cells. The sensitivity panel and primary conditional summaries use at least 70\% baseline accuracy before rounding. This screen identifies an observable behavior. It makes conclusions conditional on baseline competence.

\subsection{Background text and actual language-model cost}\label{sec:5.2}

Forty Project Gutenberg books supply 544 English windows. Narrative, encyclopedic and technical prose contribute 160 windows each, split equally between fitting and validation. A separate 64 windows of essays, memoirs and fiction constitute Eval-General. Books are disjoint across splits. The manifest identifies editions and hashes normalized passages. Windows reset context and sample historical written English. Authors and short phrases can recur. Generalization to dialogue, code and other languages is untested.

All unpadded activations, including those at the last position, enter the fitting moment. For language modeling we omit the last position as a source because it has no successor. With \(N\) valid predictions, original and edited distributions \(p_i,q_i\) and observed continuations \(w_i\), our two scores are

\begin{equation}\label{eq:metrics}
K=\frac{1}{N}\sum_i\sum_w p_i(w)\log\frac{p_i(w)}{q_i(w)},\qquad
P(q)=\exp\left(-\frac{1}{N}\sum_i\log q_i(w_i)\right).
\end{equation}

Every vocabulary item enters the partition. Relative perplexity change is \(100[P(q)/P(p)-1]\). A negative change is possible on finite text. Different tokenizers also prevent a direct reading of cross-family perplexity differences as competence gaps.

\subsection{Direction sampling and fitting}\label{sec:5.3}

We contrast the first sixteen uncentered principal components of narrative activations (Act16) with isotropic directions (IID). The terminal sweep uses 128 coupled draws, both signs, and either a 5\% step in Frobenius norm or a matched RMS output step relative to the original bias-free projection. The latter uses each of three validation registers, the training side of the task, or an oracle with access to test activations. The oracle diagnoses transfer. It cannot be used for model selection. The separate dose sweep uses 32 shared output draws per undirected axis and a supervised output for the aligned axis.

For depth we change the projection at the scored position only. The prefix therefore remains available for exact causal reuse. The SmolLM2 panel draws eight pairs from each of eight agreement and eight fact families, excluding replacements, and tests 64 coupled directions at blocks 1, 8, 15, 22, 29 and 30. This extends the earlier panel of 64 pairs and 32 directions, retaining its shared observations. All downstream attention and feed-forward transformations at the affected position are recomputed. We juxtapose this diagnostic with archived Pythia and GPT-2 depth measurements. Their sampling and calibration differ. Only the terminal study pools the seven checkpoints under the common full-panel protocol.

We search \(\gamma\in\{0.05,0.15,0.30,0.50\}\) and \(\beta\in\{0.02,0.05,0.15\}\) at \(\tau=0.001\). The inner score divides validation paired RMS by the square root of forward KL. The first aligned mode receives an RMS step of 0.008 times the pre-normalization scale. Four complete passages per fold are indexed by \(f+16j\) for \(f,j\in\{0,1,2,3\}\). The selected coefficients transfer to the penultimate projection, where the directions are refitted using that block's own activations and gradients.

\subsection{Deterministic divergence matching and steering}\label{sec:5.4}

Each outer fold supplies one shared weight update for its held-out prompts and the corresponding families in both other tasks. Every token is affected. The penultimate experiment recomputes the last attention operation with all changed keys and values. Whole calibration documents are assigned to folds. Each consecutive group of sixteen Eval-General documents receives the corresponding fitted update. Thus every prediction contributes once to the estimate of a cross-fitted policy. The estimate does not describe one fixed edited checkpoint evaluated on every passage.

Brent's method solves for one positive scalar per policy, task, block, sign and budget on validation passages 12, 28, 44 and 60 (zero based). These lie outside the selection panel. The relative tolerance for pooled KL is \(10^{-7}\). Blind KL is free to differ. No dose is retuned on Eval-General. For a terminal write the normalized logit change can be calculated from the original logits and projected output directions. The penultimate calculation uses the nonlinear suffix. We store each root trace and token-level KL and log-loss differences. Most cached activations and large blind readouts use single precision, while inner products for fitting, root statistics and the independent reference checks use double precision.

The sensitivity anchors are 0.0005, 0.001 and 0.005 nats per prediction. The leading mode, a draw in the first eight modes and a draw in a random sixteen-dimensional frame all induce rank-one updates with the same seeded output for each fold. Aligned also learns its output. Naive uses 128 historical last-slot activations with multiplicative diagonal ridge \(10^{-4}\). Paired uses the unwhitened task operator. DiffPC, RawPC and CalPC use difference, prompt and calibration components respectively. We also test the two extremes of the thin weight spectrum, a constant direction and a permuted supported mode.

For steering we test both signs at 0.001, 0.005 and 0.01 nats. Direct jointly fits the read and write. Safe aligns writes after choosing the pencil modes. Each uses ranks one and four. The Euclidean control is a best rank-one approximation to the mean gradient. Null restricts the read to the lowest-energy quarter of background eigenvectors. The two prompt PCs receive aligned outputs. Comparisons across different ranks describe different capacity budgets. A strict margin hit requires movement in the intended direction, a relative PPL increase below 1\% and an accuracy decline below one percentage point on each unrelated task. The parallel accuracy flag requires actual movement of the decision rate.

\subsection{Counterfactual targets and simultaneous compression}\label{sec:5.5}

The counterfactual panel starts with canonical clozes for which both GPT-2 and SmolLM2 rank the original token first. We select 32 edit subjects and 32 different neighbors from the shared successes. Targets rotate within relation. Surface cues in city names and surnames can suffice for some completions. This deliberate screen differs from the unfiltered paired task design. We group requests in fixed batches of one, four, eight and sixteen. Each batch starts from the unmodified model.

A ridge inverse of the vocabulary readout gives a residual target for each request. At the terminal block we calibrate one multiplier per method and batch to give every new token a lead of at least 0.1 logit. The controls use identity ridge (ROME-style), a low-energy subspace (Null) or Euclidean distance. These proxies isolate metric choices. The supplement gives their linear systems and the candidate screen.

We compare GPT-2 blocks 6 and 12 and SmolLM2 blocks 15 and 30. BatchEdit uses \((\gamma,\beta)=(0.15,0.05)\) and BatchEdit-Tight uses \((0.02,0.01)\), both with penalty one. The middle write keeps the terminal residual targets. We recompute the entire suffix including attention at all positions. A common multiplier per batch starts from the median middle-to-terminal residual norm ratio times successive powers of two from 0.25 to 32. We bisect the first bracket meeting the group threshold five times. If all trials fall short we maximize the number of canonical hits, then the minimum lead, then prefer the smaller dose. Scaling keeps the original multiplier fixed. Neither alternative prompts nor blind text guide this search.

We measure greedy success on the canonical and alternative wordings, transfer on alternatives originally answered correctly, change in new-versus-old log odds, and retention of a neighbor's answer. Blind KL and perplexity use the full vocabulary. With sixteen requests both writes score all 64 Eval-General documents. For smaller batches one fixed permutation (seed 77131) assigns each document to one write, giving two, eight or sixteen documents per write for batch sizes one, four or eight. The allocation is shared across methods, layers and coordinate systems. It samples the edit-by-document grid. The supplement also retains the earlier fully crossed terminal estimates.

Compression changes all six output projections in final Pythia-31M and Pythia-70M, the final six in GPT-2 and the final ten in SmolLM2. Within a model we round each retained fraction (20\%, 30\%, 40\% or 50\%) times output width to the nearest integer. Weight truncation, whitened truncation, exact protection of four or eight modes and soft weighting use identical factor dimensions. We set \(\mu=0.5\) in the diagonal normalization of Section~\ref{sec:4.4}. Hard protection uses \(\gamma=0.15,\beta=0.05\). In this first comparison each proposal uses the original uncompressed states. Every downstream layer receives the recomputed activations in the joint test. The task moment uses four agreement families. The other four (zero-based groups 1, 3, 5 and 7) are held out. We also measure fact and retrieval performance and full-sequence perplexity. A factorized projection costs \(K(d+m)\) stored coefficients and multiply-accumulates per token, excluding a common bias. This count alone cannot predict end-to-end latency.

For GPT-2 and SmolLM2 we then vary the standardized mixing weight over \(\{0,\allowbreak 0.02,\allowbreak 0.05,\allowbreak 0.15,\allowbreak 0.50\}\) at 30\%, 40\% and 50\% rank. Zero gives activation whitening. A point is dominated if another at the same model and rank has at least its accuracy and no greater blind perplexity, with at least one strict advantage. At 30\% and 50\% we also fit weights 0, 0.05 and 0.15 sequentially. Each previous replacement stays in the network while we recompute actual calibration activations, training activations and task gradients for the next fit. Both schedules propagate all replacements at evaluation. These are fixed comparisons. The blind panel describes costs and cannot serve as a development set.

\subsection{Statistical units}\label{sec:5.6}

Whole template families are resampled together for 2,000 bootstrap draws, with a second independent resampling of coupled directions for the randomized budget study. Within-cell intervals condition on fixed fits, doses and texts. We record exact group swaps as a second diagnostic. For aggregate contrasts we enumerate the exact sign distribution of nonzero signed midranks, using log ratios for positive response ratios and oriented differences for steering. Benjamini-Hochberg adjustment is applied across the nonidentity comparisons of each endpoint, separately for cellwise and aggregate tests. A trajectory analysis first takes the median within each training run. Shared templates and related checkpoints limit the cellwise interpretation. With five trajectories the smallest possible two-sided sign probability is 0.0625.

Batch intervals are paired percentiles from 2,000 resamples of complete request groups with their assigned documents. We exclude draws with empty denominators only for the conditional rate. At sixteen requests only two groups remain. For the first compression comparison we enumerate all ordered resamples and sign flips of the four held-out families. These calculations describe stability to the observed clusters. They do not include refitting or resampling a language-model pretraining run.

\section{Coordinate tests, budget reversals and finite responses}\label{sec:6}

\subsection{A native test of channel transport}\label{sec:6.1}

The SmolLM2 implementation loads the BF16 checkpoint into a decoder with 30 pre-normalized residual blocks, nine query heads, three key-value heads, non-interleaved rotary embeddings and a tied vocabulary readout. We compare it with a separately implemented double-precision reference using complex phases, replicated keys and values, and separate projections. The reference materializes changes to the shared down projections in both final blocks. The sample covers 48 prompts, 653 valid positions and 32,096,256 logits per pass. Maximum absolute errors were 7.82e-14 before and 7.19e-14 after editing. The largest hidden activation discrepancy across both passes was 2.2e-13. The largest pullback error over 1,440 gradient vectors was 1.43e-15.

An auxiliary stress test changed the order of normalization, contraction and multiplication. Its largest edited residual-stream difference was 2.86e-11, above the primary tolerance of 1e-11. The corresponding output difference was 1.72e-13. These checks cover the sampled paths. In the mixed-precision penultimate trials, the maximum change in the unedited residual on rerunning the suffix was 0.000122 on blind text and 0.00139 on the calibration panel. We subtract each path's zero-dose output before adding the change to the common cached baseline. The tolerance checks establish neither bitwise identity nor double-precision accuracy for the large-scale trials.

\begin{figure}[htbp]
\centering
\includegraphics[width=\linewidth,height=.655\textheight,keepaspectratio]{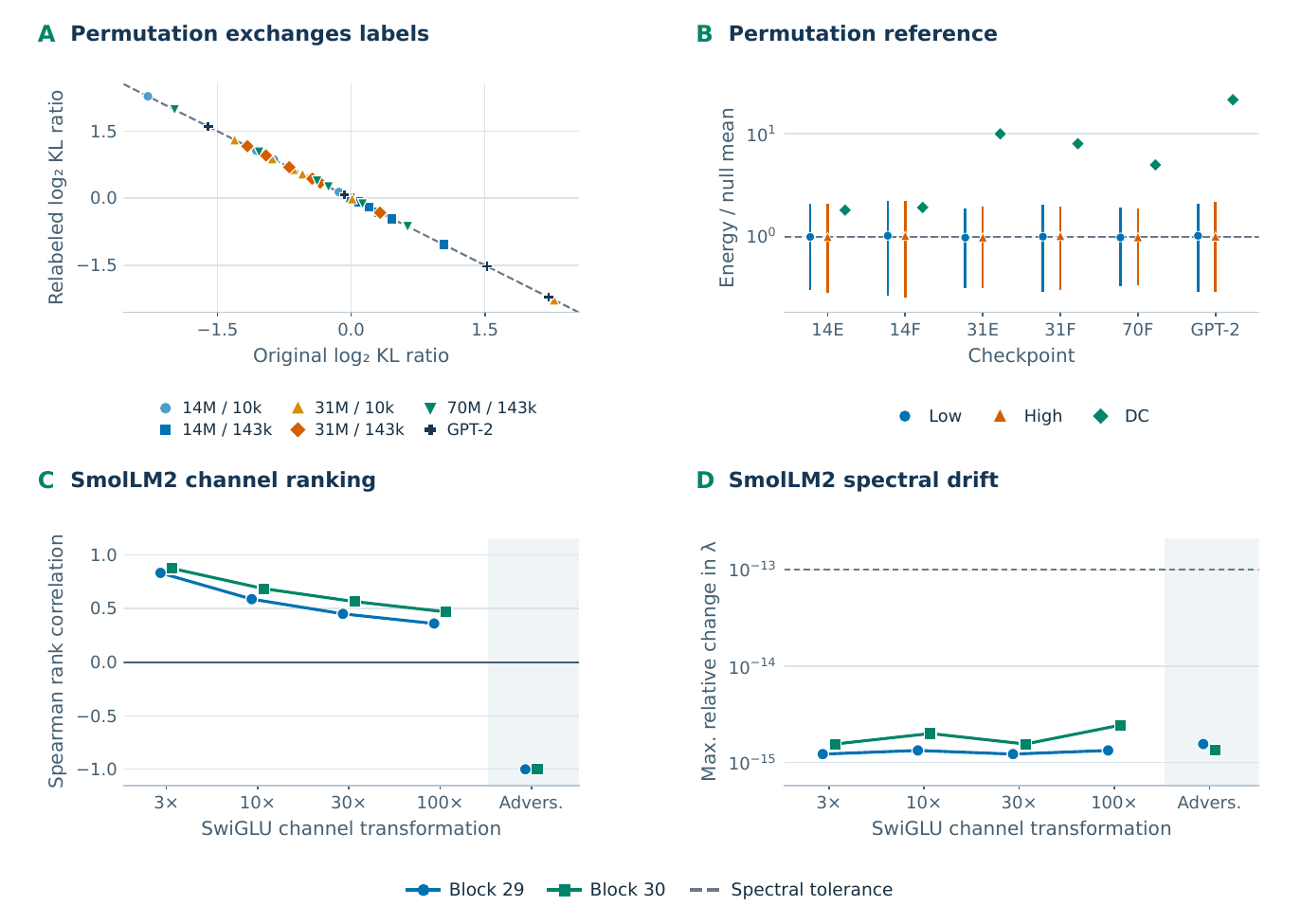}
\caption{Coordinate tests. A and B use archived GELU controls. A compares low-to-high frequency KL ratios before and after relabeling. B shows means and central 80 percent ranges over 1,024 permutations relative to the isotropic zero-sum reference. E and F mark early and final checkpoints. DC denotes the constant direction. C and D show channel RMS rank correlation and Safe-FSP eigenvalue drift under SmolLM2 rescaling. Shading marks the adversarial transform.}
\label{fig:2}
\end{figure}

For blocks 29 and 30 we rescaled the up projection and inversely scaled the down projection, retaining the gate. Random spans were 3, 10, 30 and 100. The adversarial choice reversed the order of channel RMS values. Across these transformations the minimum rank correlation was -1. The maximum unedited logit difference was 4e-14. The maximum relative drift over the reported eigenvalues was 2.44e-15, with maximum absolute difference 3.25e-19. A channel ranking can therefore change even when the supported spectrum and the input-output function remain stable to numerical precision. The archived permutation control for GELU isolates a related ambiguity without requiring a scaling symmetry.

\subsection{What changes when the perturbation is priced?}\label{sec:6.2}

At fixed parameter norm, the activation subspace exceeded IID in 18 of 18 eligible cells. Charging for narrative output energy reduced the median paired ratio from 4.9 to 0.549. The point comparison reversed in 18 of 18 cells. In 18 cells the two relevant intervals excluded one in opposite directions and both adjusted probabilities fell below 0.05. The corresponding supported counts were 17 for encyclopedic and 17 for technical text. Within-task and oracle matching are useful stress tests because they change the population used to price an update.

\begin{table}[htbp]
\centering
\caption{Sensitivity to the perturbation budget. Point counts eligible cells with Act16/IID above one for Norm and reversals against Norm elsewhere. Supported counts require both relevant intervals to exclude one and BH q below 0.05. Median is the eligible paired RMS ratio. The last two columns report SmolLM2-135M agreement. Conditional 95\% intervals resample eight template families and 128 shared write directions independently, with 2,000 draws. BH covers all 126 cells. Oracle uses the evaluation prompts for scaling.}
\label{tab:2}
\footnotesize\setlength{\tabcolsep}{3pt}
\begin{tabular*}{\linewidth}{@{\extracolsep{\fill}}lrrrrr@{}}
\toprule
Budget & Point & Supported & Median & SmolLM2 [95\% CI] & q \\
\midrule
Norm & 18/18 & 18/18 & 4.896 & 10.44 [8.52, 13.35] & 0.00133 \\
Narrative & 18/18 & 18/18 & 0.549 & 0.79 [0.67, 0.92] & 0.00706 \\
Encyclopedic & 18/18 & 17/18 & 0.608 & 0.92 [0.75, 1.10] & 0.333 \\
Technical & 18/18 & 17/18 & 0.636 & 0.92 [0.73, 1.12] & 0.405 \\
Within & 18/18 & 14/18 & 0.739 & 0.89 [0.71, 1.08] & 0.249 \\
Oracle & 18/18 & 17/18 & 0.692 & 0.84 [0.72, 0.98] & 0.0352 \\
\bottomrule
\end{tabular*}
\end{table}

\begin{figure}[htbp]
\centering
\includegraphics[width=\linewidth,height=.655\textheight,keepaspectratio]{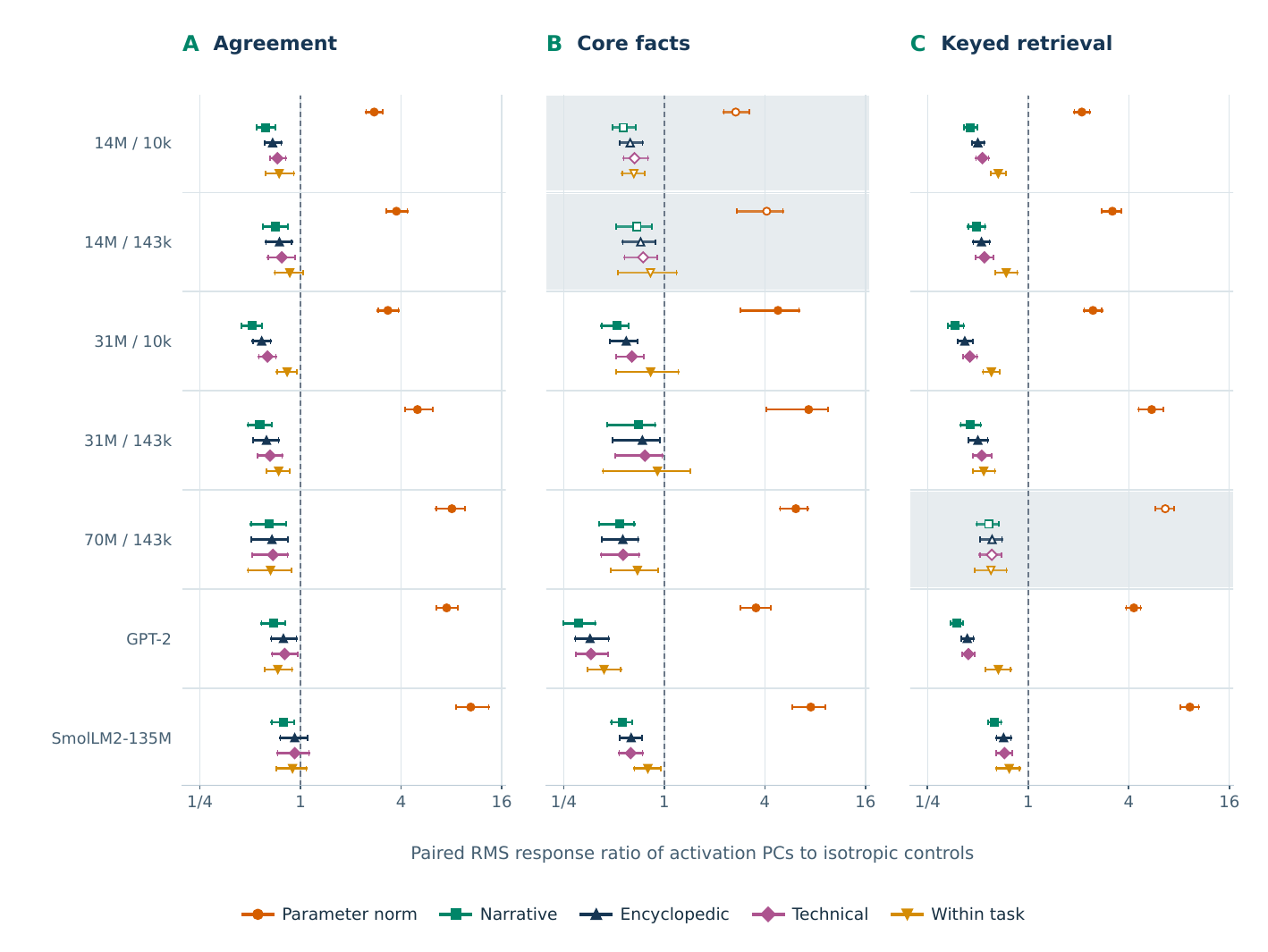}
\caption{Budget comparisons by checkpoint and task. Points combine both perturbation signs. Bars show pointwise 95 percent bootstrap intervals from crossed resampling of directions and template families. Dashed lines mark equal RMS responses. Shaded rows with open symbols fall below the baseline accuracy threshold. Checkpoints share templates.}
\label{fig:3}
\end{figure}

For SmolLM2 agreement alone, the estimates at equal parameter and narrative costs were 10.4 and 0.786. Table~\ref{tab:2} gives the interval for each budget. Figure~\ref{fig:3} includes baseline failures, so the dependence on eligibility can be inspected directly. Pooling the checkpoints into one mean without preserving task labels would conceal these comparisons.

\subsection{Pairing isolates context dependence}\label{sec:6.3}

For narrative matching, the median single-prompt ratio was 0.847, compared with a paired ratio of 0.549. On the oracle panel the corresponding values were 1.01 and 0.692. Matching activation energy on the test set removes an important source of transfer differences, but does not force gradient alignment or cancellation to agree. A write can move both continuations in the same direction across the two contexts. Reversing the candidate labels then removes that shared component.

\begin{table}[htbp]
\centering
\caption{Mechanism of the paired response. Each column gives its own median across 18 eligible cells. The first four factors multiply to the isotropic linear ratio within each cell. Single and Pair compare finite RMS changes before and after pairing. Oracle is a diagnostic.}
\label{tab:3}
\footnotesize\setlength{\tabcolsep}{3pt}
\begin{tabular*}{\linewidth}{@{\extracolsep{\fill}}lrrrrrrr@{}}
\toprule
Budget & Cal. & Transfer & Readout & Cancel. & Linear & Single & Pair \\
\midrule
Norm & 6.798 & 0.847 & 0.998 & 0.613 & 3.479 & 5.632 & 4.896 \\
Narrative & 1.000 & 0.808 & 1.000 & 0.658 & 0.545 & 0.847 & 0.549 \\
Encyclopedic & 1.000 & 0.898 & 1.001 & 0.661 & 0.596 & 0.936 & 0.608 \\
Technical & 1.000 & 0.951 & 1.001 & 0.660 & 0.610 & 0.966 & 0.636 \\
Within & 1.000 & 1.003 & 1.000 & 0.716 & 0.718 & 1.010 & 0.739 \\
Oracle & 1.000 & 1.000 & 1.001 & 0.712 & 0.711 & 1.005 & 0.692 \\
\bottomrule
\end{tabular*}
\end{table}

Under narrative matching the cancellation factor ranged from 0.4 to 0.777. Multiplication of the four factors reconstructs the linear response within a cell. Products of independently reported column medians need not equal the median of those products. The plotted associations with contrast efficiency summarize variation across these cells and do not identify a causal effect of effective rank.

\begin{figure}[htbp]
\centering
\includegraphics[width=\linewidth,height=.655\textheight,keepaspectratio]{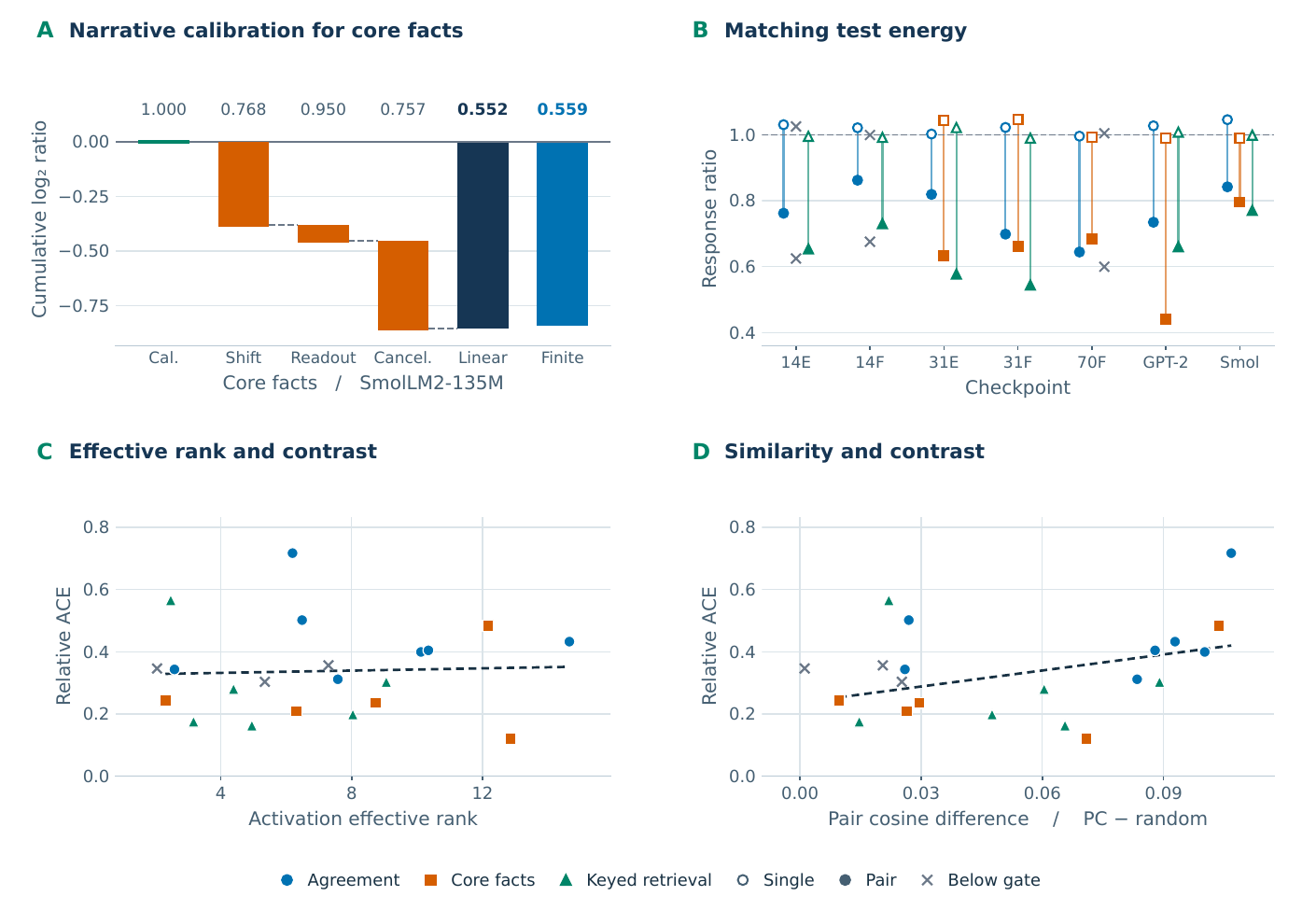}
\caption{Decomposing the response. A shows multiplicative factors followed by linear and finite totals at the checkpoint with the best baseline factual accuracy. B contrasts single and paired responses after matching test energy, an oracle diagnostic. E and F denote early and final checkpoints. C and D compare contrast efficiency relative to the isotropic reference (ACE) with effective rank and the difference in pair cosine similarity between activation and random subspaces. Dashed fits use eligible cells.}
\label{fig:4}
\end{figure}

\subsection{Propagation and dose}\label{sec:6.4}

The expanded SmolLM2 panel combines 128 pairs with 64 directions per block. The point ranking reversed at 6 of 6 blocks. The narrative-matched ratio changed from 0.979 at the first block to 0.68 at the last. At block 30 the 95\% interval was {[}0.561, 0.801{]}. Across the six blocks, 4 pairs of bootstrap intervals excluded parity in opposite directions. After 2,000 crossed resamples and adjustment across twelve block-budget tests, 2 blocks also met the joint requirement that both adjusted probabilities fall below 0.05. These were blocks 22 and 30. For blocks 1, 8, 15, 22, 29 and 30 the larger of each pair of adjusted probabilities was 0.8301, 0.05277, 0.8301, 0.04573, 0.05277, 0.007496, respectively.

Agreement and facts reversed separately at 5 and 5 blocks in point estimates. The pooled count combines the two task families with equal weights. We expanded the sample after examining the smaller panel. Its observations remain in the larger sample, so this analysis cannot serve as an independent replication. Position-specific writes also limit comparisons with shared edits.

\begin{figure}[htbp]
\centering
\includegraphics[width=\linewidth,height=.655\textheight,keepaspectratio]{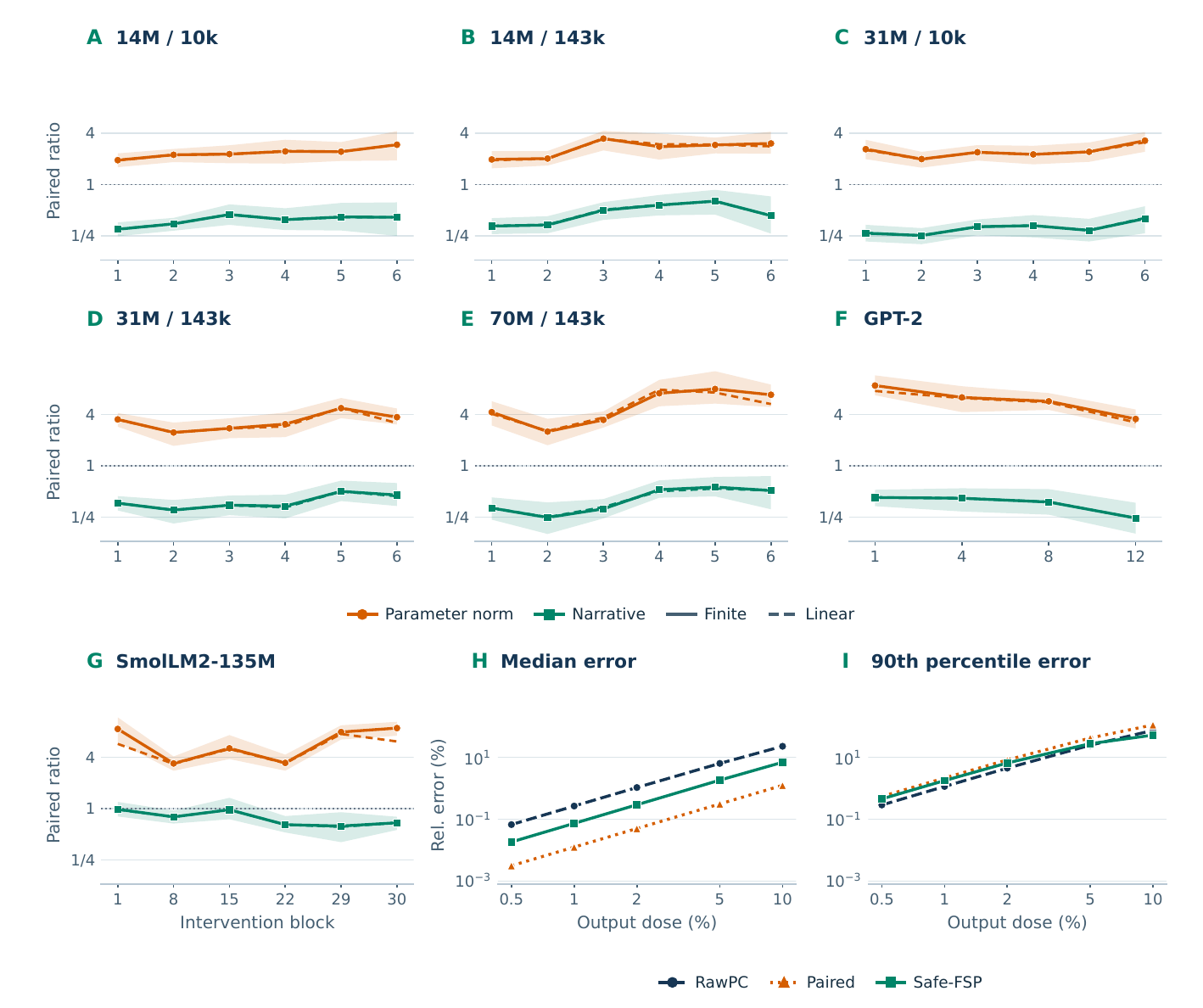}
\caption{Depth and linear approximation. A--F use archived scored-position tests. G uses 128 pairs and 64 directions per arm with all-token narrative calibration on SmolLM2. Ratios compare activation PCs with isotropic directions after downstream propagation. Shading shows pointwise 95 percent bootstrap intervals. H and I summarize absolute relative deviations of finite from linear RMS over eligible final-block cells.}
\label{fig:5}
\end{figure}

Across eligible terminal cells, median absolute relative disagreement between finite and linear RMS for Safe-FSP was 0.0184\% at the smallest dose and 7.017\% at the largest. Even with a fixed axis, final normalization and propagation can change the ordering at a finite step. We use actual divergences for the next experiment.

\subsection{Numerical support and equal calibration divergence}\label{sec:6.5}

The raw and standardized narrative moments were both numerically full rank in 14 of 14 block-checkpoint tests, with a cutoff of machine precision times width times the largest eigenvalue. The maximum leading residual on eligible folds was 1.54e-13 in original coordinates and 6.04e-14 in standardized coordinates. Across the full diagnostic grid the peak eigenvalue was 4.63e+31 for the historical last-slot arm and 498 for the supported estimator. Both the data used to calibrate the cost and the metric differ in this contrast.

\begin{figure}[htbp]
\centering
\includegraphics[width=\linewidth,height=.655\textheight,keepaspectratio]{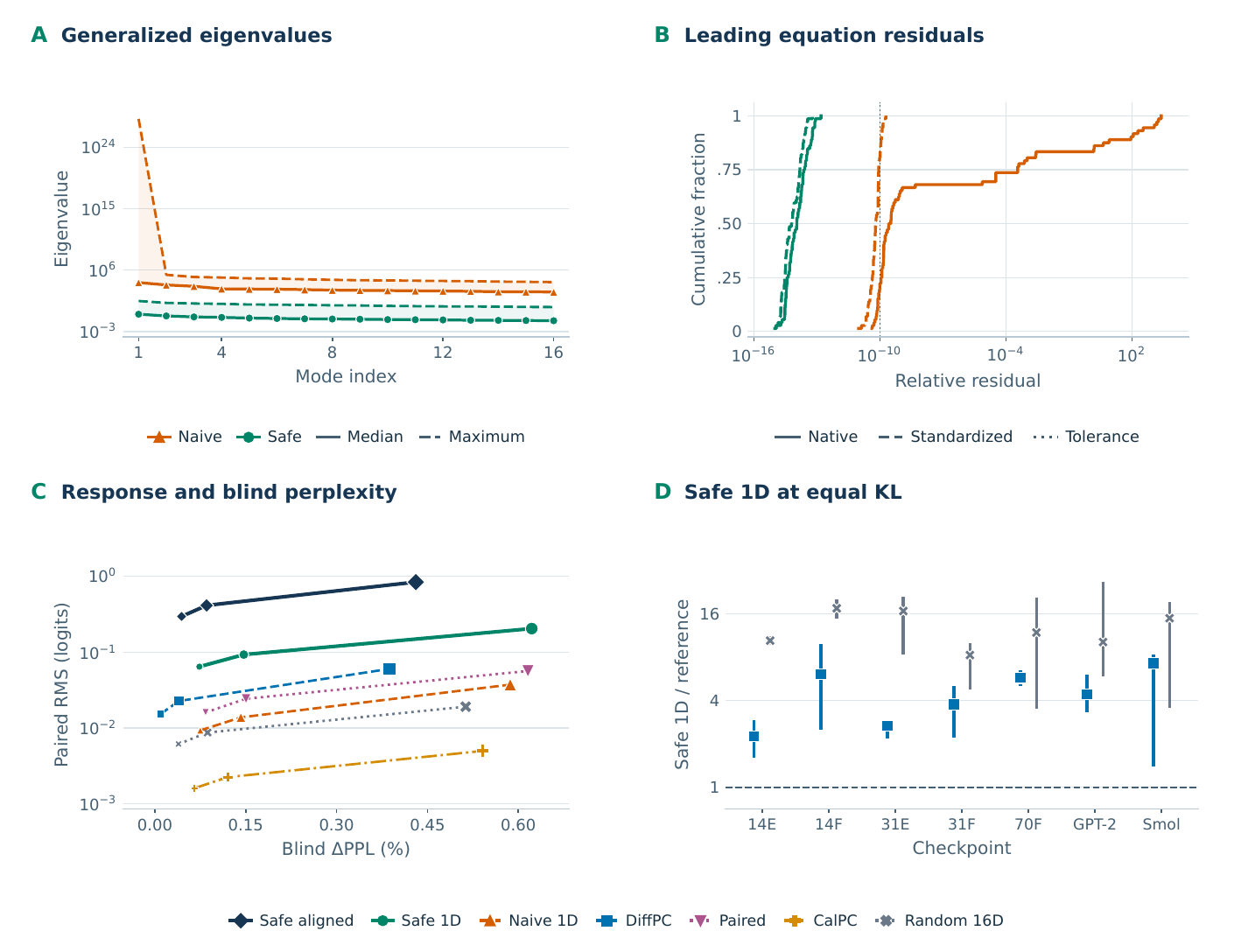}
\caption{Support and deterministic KL matching. A, eigenvalue summaries over eligible final-block folds. B, cumulative leading-mode residuals. C, median paired RMS and blind perplexity change. Larger markers indicate higher calibration KL. D, median and range across eligible tasks at 0.001 nat per token for Safe 1D relative to DiffPC (squares) and random directions (crosses). E and F mark early and final checkpoints. Smol denotes SmolLM2.}
\label{fig:6}
\end{figure}

\begin{table}[htbp]
\centering
\caption{Matched at 0.001 nats on calibration text. RMS, blind KL (thousandths of a nat) and PPL change (\%) are medians over 18 eligible cells. Ratio and Wins compare Safe-1D with the row arm by paired RMS. Smol gives the row RMS for eligible SmolLM2 tasks.}
\label{tab:4}
\footnotesize\setlength{\tabcolsep}{3pt}
\begin{tabular*}{\linewidth}{@{\extracolsep{\fill}}lrrrrrr@{}}
\toprule
Arm & RMS & KL & PPL & Ratio & Wins & Smol \\
\midrule
Safe-1D & 0.0928 & 1.03 & 0.147 & 1 & -- & 0.066 \\
Safe-8D & 0.0539 & 1.04 & 0.0741 & 1.79 & 15 & 0.0506 \\
Aligned & 0.412 & 0.88 & 0.0854 & 0.302 & 2 & 0.0941 \\
Naive-1D & 0.0138 & 1.1 & 0.142 & 5.51 & 17 & 0.0175 \\
Paired & 0.0243 & 0.966 & 0.15 & 4.61 & 18 & 0.011 \\
DiffPC & 0.0227 & 0.94 & 0.0398 & 3.59 & 18 & 0.0217 \\
RawPC & 0.00558 & 0.991 & 0.0772 & 16.2 & 18 & 0.00512 \\
CalPC & 0.00226 & 0.991 & 0.12 & 37.8 & 18 & 0.00204 \\
SVD-top & 0.00309 & 1.13 & 0.126 & 26.1 & 18 & 0.000806 \\
SVD-tail & 0.00789 & 1.02 & 0.12 & 11.3 & 18 & 0.0152 \\
DC & 0.00548 & 1.11 & 0.101 & 18.4 & 18 & 0.0105 \\
Random-16D & 0.00873 & 1.06 & 0.087 & 10.6 & 18 & 0.0119 \\
Shuffled-FSP & 0.00863 & 0.996 & 0.0581 & 11.5 & 18 & 0.00876 \\
\bottomrule
\end{tabular*}
\end{table}

Pooling the counts across all three anchors, the leading supported mode exceeded DiffPC in 54 of 54 paired comparisons and the random frame in 54 of 54. These are repeated observations on the same cells. A different baseline illustrates the limits of this result. For factual prompts on SmolLM2 at 0.001 nats, the ratio to the historical last-slot estimator was only 0.35. Regularizing a denominator does not guarantee a larger response in every finite trial.

The central contrast with DiffPC favored Safe-1D in 18 of 18 comparisons, with a median ratio of 3.59, a minimum of 1.43 and adjusted cell-level q = 1.02e-5. Against Random-16D the corresponding win count was 18 and the median was 10.6. These are responses to a shared stochastic draw fixed before root finding. A large ratio against a nearly silent comparator can be uninformative. The table also gives absolute RMS changes.

The largest relative root error over 2,718 solved targets was 5.85e-10. Blind costs offer a second perspective. Dividing each RMS by the square root of its own blind KL gave a median Safe-1D to DiffPC efficiency ratio of 3.11. This is descriptive and uses no second calibration. The trajectory test for the original ratio gave p = 0.0625 and adjusted q = 0.0625 across 5 units. Removing the two replaced pairs from scoring left 382 common pairs, changed 0 baseline eligibility decisions and gave a median ratio of 3.59 on the original eligible cells.

\section{Applications to shared weights}\label{sec:7}

\subsection{Signed changes and discrete decisions}\label{sec:7.1}

At the last block and 0.001 nats, Direct-1 produced median oriented changes of 0.377 logits for enhancement and 0.418 for suppression. Null gave 0.206 and 0.215. Computing differences within cells before pooling, the Direct-1 advantage over Null was +0.204 logits (15 of 18 positive, adjusted q = 0.000599) for enhancement and +0.172 logits (16 of 18 positive, adjusted q = 0.000481) for suppression. The signed objective in Theorem~\ref{thm:4B} concerns a local quadratic cost. Curvature, validation text and the final operating point all affect the measured KL comparison.

\begin{table}[htbp]
\centering
\caption{Median steering at 0.001 nats, including SmolLM2. L and P denote last and penultimate blocks. Up and Down are oriented logit gains. Save is the percent of errors rescued by enhancement, Acc the suppression change in accuracy (points). Other is unrelated accuracy retention (\%) and PPL is relative change (\%), pooled over signs. Hits require the intended mean shift under both collateral limits.}
\label{tab:5}
\footnotesize\setlength{\tabcolsep}{3pt}
\begin{tabular*}{\linewidth}{@{\extracolsep{\fill}}lrrrrrrr@{}}
\toprule
Editor & Up & Down & Save & Acc & Other & PPL & Hits \\
\midrule
L Direct-1 & 0.377 & 0.418 & 3.49 & -0.977 & 100 & 0.0808 & 34/36 \\
L Direct-4 & 0.32 & 0.332 & 3.49 & -0.391 & 100 & 0.0782 & 35/36 \\
L Safe-1 & 0.265 & 0.275 & 0 & 0 & 100 & 0.0854 & 32/36 \\
L Safe-4 & 0.22 & 0.226 & 5.07 & -0.195 & 100 & 0.116 & 33/36 \\
L Euclidean & 0.152 & 0.147 & 0 & 0 & 100 & 0.0856 & 33/36 \\
L Null & 0.206 & 0.215 & 3.24 & -0.586 & 100 & 0.0877 & 36/36 \\
L DiffPC & 0.0621 & 0.0638 & 2.08 & 0 & 100 & 0.0842 & 32/36 \\
L RawPC & 0.0531 & 0.0524 & 1.47 & -0.391 & 100 & 0.101 & 34/36 \\
P Direct-1 & 0.947 & 0.762 & 11.5 & -2.15 & 100 & 0.122 & 32/36 \\
P Direct-4 & 1.25 & 0.905 & 9.34 & -1.56 & 100 & 0.122 & 32/36 \\
P Safe-1 & 0.724 & 0.665 & 6.39 & -1.37 & 100 & 0.121 & 32/36 \\
P Safe-4 & 0.867 & 0.737 & 6.71 & -1.17 & 99.77 & 0.104 & 32/36 \\
P Euclidean & 0.215 & 0.209 & 0 & 0 & 99.89 & 0.104 & 34/36 \\
P Null & 0.468 & 0.446 & 6.96 & -0.977 & 100 & 0.0923 & 32/36 \\
P DiffPC & 0.21 & 0.194 & 0 & 0 & 100 & 0.118 & 32/36 \\
P RawPC & 0.172 & 0.16 & 0 & -0.195 & 100 & 0.105 & 34/36 \\
\bottomrule
\end{tabular*}
\end{table}

At equal rank four, the enhancement difference between Direct and the aligned pencil was +0.0844 logits (18 of 18 positive, adjusted q = 1.94e-5). Direct-1 met the margin and collateral criterion in 34 of 36 last-block cases, compared with 36 of 36 for Null. Thus the larger median shifts came with fewer joint hits. Requiring an accuracy change reduced the corresponding question to whether a prompt crossed zero, with 17 joint hits. Direct-4 met the margin criterion in 35 of 36 cases. Enhancement can still fail to rescue an initially wrong answer, and a positive average change can coexist with a new error.

Both Direct-1 misses occurred on Pythia-70M facts. The raw changes were -0.00293 and +0.00272 logits for intended enhancement and suppression, respectively. Both were near zero and had the wrong sign. All 36 of 36 passed the specified collateral thresholds. That check alone cannot establish safety on unmeasured tasks. One block earlier the ratios of median oriented gains for Direct-4 versus Null were 2.67 and 2.03 for the two directions.

At the higher 0.01-nat anchor, last-block Direct-4 gave the smallest median increase in blind perplexity (+0.805\%) and the largest joint margin-and-cost count (21 of 36) among the eight rules. This ranking is specific to the median and site. Its mean PPL increase was +1.06\%, above the Euclidean mean of +0.926\%.

For a separate transport test, we refitted each rank-one rule on the same agreement split after a thirtyfold rescaling. We fixed an output RMS step of 1\% of the original calibration RMS. This setting allows a before-and-after comparison for each method. It does not impose equal blind costs across methods. After mapping the updates back, the maximum angular changes over the two blocks were 2.24e-13 degrees for Direct, 58.8 for Null, 75.9 for the Euclidean gradient and 57.6 for the ridge control. Direct's maximum edited logit difference was 3.55e-14. Drift did not imply higher language-modeling loss. In 6 of 6 control comparisons the PPL increment decreased after rescaling. In block 30 the mean Euclidean gain changed from +0.0892 to -0.00691 logits. The independent batch test below uses a different target, dose and definition of success.

\begin{figure}[htbp]
\centering
\includegraphics[width=\linewidth,height=.655\textheight,keepaspectratio]{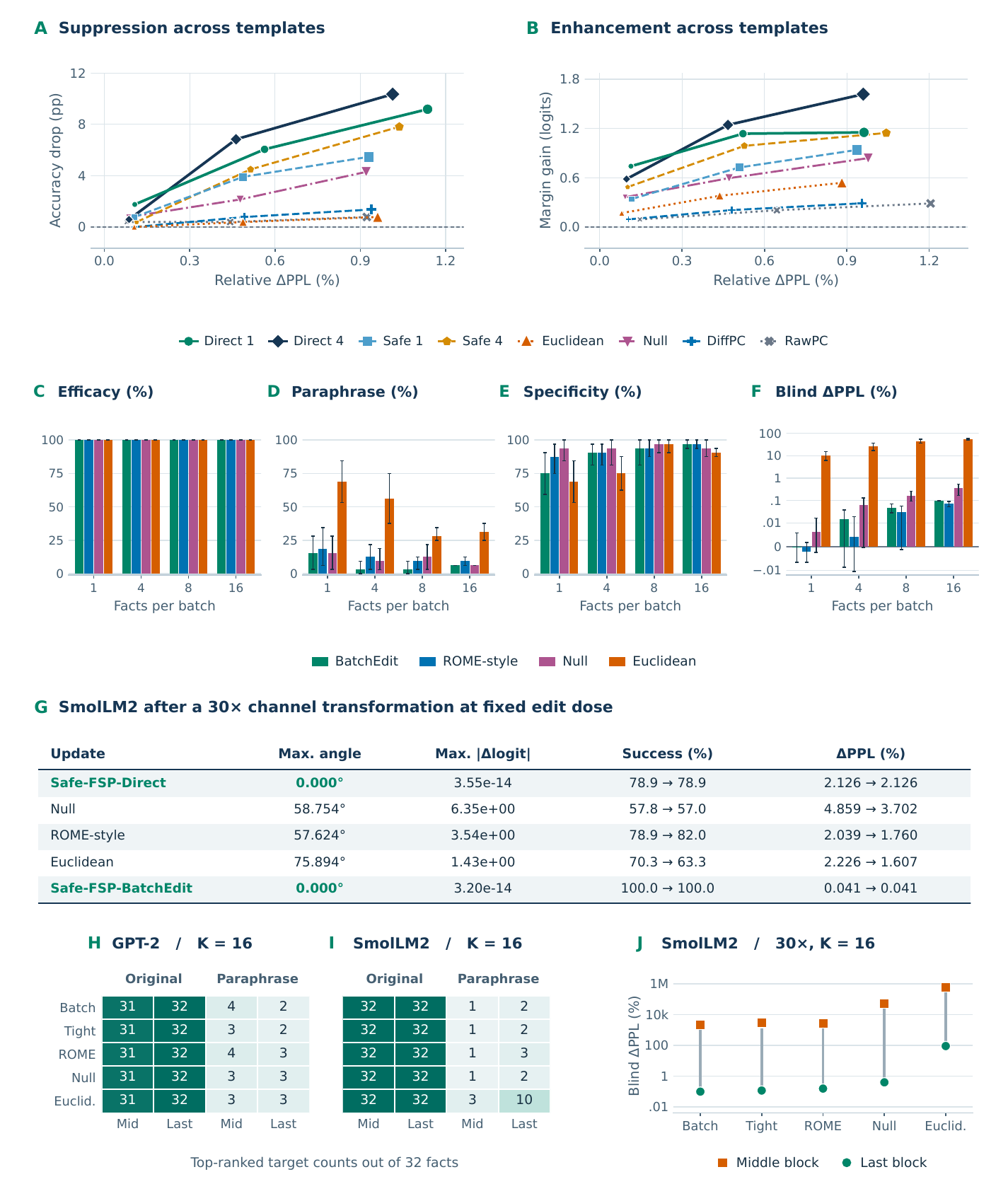}
\caption{All-position editing. A and B show eligible-cell medians. Size encodes validation KL. C--F show last-block SmolLM2 edits with 95 percent batch intervals and full passage crossing. F uses a symmetric log scale. G reports maximum drift and mean success across the last two blocks for directional edits (improved margins) or across batch sizes for last-block BatchEdit (target hits). H and I count top-ranked targets before rescaling. J compares blind costs after rescaling. H--J use two batches of 16, each evaluated on all 64 windows. The extended layer study uses paired window allocation for smaller batches. Tight denotes BatchEdit-Tight.}
\label{fig:7}
\end{figure}

\subsection{Fitting a request and transferring it}\label{sec:7.2}

Of 367 eligible clozes, 112 had the intended unedited winner on both models. We focus on batches of sixteen because every write then has the same full blind panel. Rates pool 32 subjects except for conditional transfer, which uses the 9 GPT-2 and 14 SmolLM2 alternatives initially answered correctly. A positive change in target-versus-original log odds can still leave a third token on top.

On GPT-2, moving the write from block 12 to block 6 raised paraphrase hits from 2 to 4. Among initially correct alternatives, hits rose from 1 to 4. Mean log-odds gain rose from 1.62 to 5.02. The middle fit satisfied 31 canonical prompts but retained 0 of the 31 neighbor hits achieved at the terminal block. Blind PPL changes were +0.0600\% for the last block and +1107.54\% for the middle one. Forward KL rose from 0.000452 to 2.56 nats per prediction.

On SmolLM2 both sites met all canonical requests. Moving from block 30 to 15 increased mean log-odds gain from 2.65 to 5.55, yet paraphrase hits fell from 2 to 1. Only 1 originally correct alternative transferred at each site. Neighbor retention fell from 31 to 1 out of 32. Blind PPL changes went from +0.0975\% to +2087.51\%, with KL rising from 0.00134 to 3 nats per prediction.

Reducing shrinkage from 0.15 to 0.02 and task weight from 0.05 to 0.01 did little to rescue transfer. At the middle block, BatchEdit-Tight produced 3 GPT-2 and 1 SmolLM2 paraphrase hits with PPL changes of +1178.37\% and +2822.57\%. At the last block both models retained 2 hits each, with PPL changes of +0.0856\% and +0.1149\%.

Over both models and four group sizes, moving default BatchEdit to the middle increased the paraphrase hit rate in 2 comparisons, left it unchanged in 0 and reduced it in 6. Earlier placement lets later blocks transform the write. It also subjects those blocks to changes at every preceding token. The large blind losses with transferred terminal targets caution against locating knowledge from canonical success alone. Changes in dose and intervening nonlinearities are part of this comparison.

The magnitude of the blind losses prompted a check of the middle-layer implementation. We fixed the fitted doses, solved the primal systems independently and materialized the edited weight for a double-precision forward pass from the stored middle inputs. All 192 greedy predictions agreed. On four of the blind documents per group, the maximum discrepancy in the loss change was 4.61e-5 nats across 848 predictions. This diagnostic shares the prefix and residual targets with the main calculation.

After thirtyfold rescaling at the last SmolLM2 block, default BatchEdit raised perplexity by +0.0975\% for sixteen requests. Subtracting each control's percentage increase gave the following differences in percentage points with paired 95\% intervals. The estimates were ROME -0.0563 {[}-0.102, -0.0102{]}, Null -0.296 {[}-0.356, -0.237{]}, Euclidean -89.7 {[}-123, -61.1{]}. All three intervals lie below zero for these two batches. In the original fully crossed terminal study the ROME-style control had a smaller increase at batch sizes one and four. Two groups cannot identify a population advantage.

Across sites and group sizes the maximum pulled-back angle for default BatchEdit was 1.12e-12 degrees and the largest prompt logit discrepancy was 3.2e-14. In the middle-layer trials, casting residuals to single precision can change individual blind losses. A separate double-precision check materialized both rescaled projections at blocks 29 and 30 with the same targets and multipliers. Its maximum edited logit discrepancy was 3.91e-14. This checks transport at the penultimate block without a second efficacy claim.

\subsection{What an extra reconstruction penalty buys}\label{sec:7.3}

In the archived mild single-projection test at 60\% retained rank, protecting eight modes beat whitened truncation on accuracy in 4 of 11 eligible cells. The simultaneous test makes the task and the price of intervention more demanding. At 20\% retained rank, even the smallest PPL increase among the five methods on Pythia-31M was +306\%. This is a stress regime.

Compared with whitened truncation, weighting improved held-out agreement accuracy in 6 settings, reduced it in 7 and tied in 3. The median paired difference was +0 points. Mean signed margin improved in 12 settings. Blind PPL increased in 16 of 16. The median relative PPL change against the whitened model was +2.28\%. The smallest adjusted sign-flip probability for an accuracy gain or loss was 1. Even the unadjusted two-sided test on four template families cannot resolve a conventional 5\% threshold.

At 20\% rank on GPT-2, weighting changed mean margin by +0.584 logits and accuracy by -10.2 points relative to whitening. At 30\% the accuracy difference was +1.56 points. This dependence on the decision threshold matters when the training loss is quadratic. On SmolLM2 at 50\% rank, weighted and whitened truncation retained 98.41\% and 96.03\% of agreement accuracy. They changed blind PPL by +20.4\% and +19.5\% relative to the dense model. Both fact and retrieval controls are included in the machine-readable results.

The finer grid shows why varying the task weight matters. At 30\% rank on GPT-2, raising the weight from zero to 0.15 increased agreement accuracy from 87.5\% to 89.84\% while the PPL increment rose from +12.3\% to +12.6\%. A further increase to 0.50 lowered accuracy to 89.06\% and raised the PPL increment to +13.3\%. The smaller positive weight dominated the larger one on both outcomes. On SmolLM2 only whitening remained on the accuracy-cost frontier at 30\% and 40\% rank. At 50\%, a weight of 0.50 gained +2.34 accuracy points over whitening at an extra +0.886 points of PPL increase.

Across the six model-rank grids, 5 of 24 positive weights lay on an accuracy-cost frontier. Relative to whitening, all 12 GPT-2 fits retained more mean signed margin and all 12 SmolLM2 fits retained less. Only 8 fits increased accuracy. All 24 raised blind PPL. A rule based on the margin and one based on correct decisions can therefore select different fits.

\begin{figure}[htbp]
\centering
\includegraphics[width=\linewidth,height=.655\textheight,keepaspectratio]{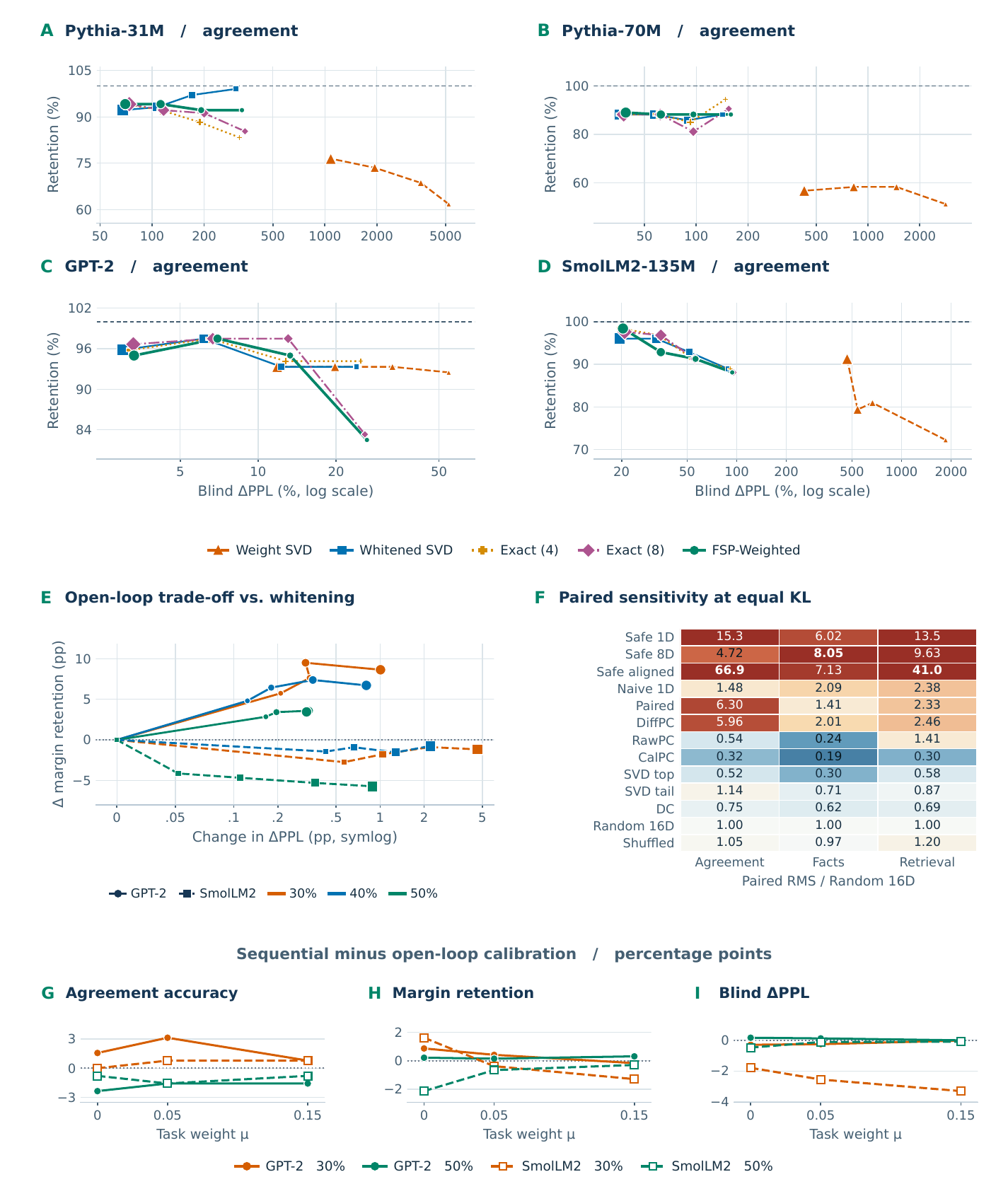}
\caption{Multilayer compression. A--D compare agreement accuracy relative to dense with blind perplexity change. Larger markers retain more rank. E traces open-loop changes from whitening at fixed rank. Marker size increases with the task weight (0, 0.02, 0.05, 0.15, 0.50). F is a separate sensitivity comparison at calibration KL of 0.001 nat per token. Bold marks column maxima. G--I show sequential minus open-loop changes at matched weight and rank. Margin retention divides the signed mean by its dense counterpart. Lower perplexity is better.}
\label{fig:8}
\end{figure}

Sequential fitting improved accuracy in 5 of 12 comparisons and tied in 1. Blind perplexity fell in 10. All 5 joint gains occurred at 30\% rank. Each coincided with a decline in mean accuracy on the fact and retrieval controls. At 50\% rank accuracy fell in all 6 cases. For a weight of 0.15 at 30\% rank, the changes from parallel to sequential fitting in accuracy, signed margin retention and PPL increase were +0.781, -0.175 and -0.0228 points on GPT-2 and +0.781, -1.3 and -3.31 points on SmolLM2. Recomputing the next input distribution and task gradients addresses a local mismatch. A favorable final decision still depends on the tolerated loss of general performance.

The archived coordinate test on Pythia-31M and SmolLM2 used diagonal factors bounded by 1/30 and 30, a possible high-to-low ratio of 900. The standardized coefficient was unchanged. The largest relative matrix error after transporting the weighted reconstruction back was 9.01e-13, versus 1.821\% to 13.59\% with raw trace normalization. These errors measure reconstructed weights. The native editing check instead uses a total span of thirty and measures directions and logits.

For 224 single-block comparisons the measured hard-protection increment occupied 63.02\% to 92.76\% of the Appendix~\ref{sec:A.7} upper bound. Across 112 matched block and rank settings the soft reconstruction reduced training-task loss and increased background reconstruction error. These statements concern the calibration matrices. Downstream layers see shifted inputs, so the same ordering need not hold for accuracy or perplexity.

\section{Related work}\label{sec:8}

\subsection{Which aspects of an edit are identifiable?}\label{sec:8.1}

A transformation can preserve an entire language model while changing the update produced by an editing rule. Wang and colleagues \citep{ref33} identify this problem for rescaled SwiGLU channels and transport several editors through balanced coordinates. Their preprint already establishes the importance of scaling equivariance for editing. We study a different construction. The task operator, its regularized cost and a channel inclusion test transform together. This lets us ask which directions transfer from a paired contrast to an edit or a fixed-rank approximation. An unchanged spectrum under rescaling establishes consistency across parameterizations. Whether those directions transfer across prompts is a separate empirical question.

The relevant group depends on the architecture. Set functions \citep{ref20} and equivariant neural functionals \citep{ref21} formalize permutation symmetry. Work on Transformer gauge groups and attention equivalence \citep{ref25, ref26, ref27} considers broader classes of transformations. Residual coordinates can also be related by signed permutations \citep{ref28}. Alignment between trained networks can use spectral correspondences \citep{ref29} or rotations inside attention \citep{ref24}. Here the group acts inside the feed-forward block and leaves the residual coordinates fixed. SmoothQuant \citep{ref75} and AWQ \citep{ref76} motivate tests under channel rescaling. QuaRot \citep{ref22} and SpinQuant \citep{ref23} also exploit rotations for quantization. An invertible rescaling in full precision isolates the effect of channel coordinates. Rounding after rescaling can change the network function.

Classical Fourier permutations \citep{ref18, ref19} explain why a low channel frequency can become a high one under relabeling. Token positions have a natural order, which makes multiscale filtering and wavelet architectures \citep{ref09, ref10} and scale analyses of contextual representations \citep{ref15, ref16, ref17} distinct from channel-index experiments. FourierFT \citep{ref39}, cosine adaptation \citep{ref40}, block-circulant adapters \citep{ref41} and WaveletFT \citep{ref42} use a chosen basis to restrict a trainable update. Frequency selection, quantization and reordering \citep{ref43, ref44, ref45}, mixtures and cosine parameterizations \citep{ref46, ref47} and learned or selected coefficient locations \citep{ref48, ref49} can change optimization even when a channel index carries no invariant frequency label. Learning the functions themselves, as in Kolmogorov--Arnold networks \citep{ref52, ref51, ref53} and adaptive activations \citep{ref54, ref55}, changes the model class. These alternatives require capacity-controlled training comparisons \citep{ref50, ref56}.

\subsection{What should a protected subspace preserve?}\label{sec:8.2}

LASER \citep{ref01} reduces rank in selected layers and evaluates the effect on reasoning. Random matrix controls \citep{ref02} and component analyses \citep{ref05} show how a weight spectrum can guide an ablation. A component removed at its native scale combines the size of the singular value, excitation by inputs and downstream sensitivity. Recent preprints vary perturbation norm, compare spectrum-matched controls or preserve a geometric mean \citep{ref06, ref07, ref08}. Each fixes a different property. Our analysis asks when direction-wise matching of output energy changes an ordering and how closely it predicts a finite distributional cost.

SVD-LLM \citep{ref03} uses activation whitening and sequential updates. Fisher-weighted compression \citep{ref04} incorporates sensitivity. IO-SVD \citep{ref82} uses a KL-derived output metric as well as input whitening. DipSVD \citep{ref70} combines channel weighting with layer-dependent compression. Block and model refinement can compensate for interactions that layerwise optima miss \citep{ref77}. Truncating a whitened matrix uses classical low-rank approximation \citep{ref81}. We compare exact agreement on a selected span with a soft penalty derived from the same paired gradients used for editing. The latter acts only on the input side. We match stored rank layer by layer, compare open-loop and sequential moment refitting in Section~\ref{sec:7.3}, and omit closed-form weight-error compensation, adaptive rank reallocation and subsequent fine-tuning.

A ratio of quadratic forms is familiar from discriminative PCA \citep{ref68}, and contrastive subspaces can distinguish semantic content from paraphrase variation \citep{ref66}. Fan's variational principle \citep{ref65} supplies the trace optimum. The numerator here is the derivative of a shared projection update on two prompts. Squaring after the signed sum retains cancellation. Anisotropy \citep{ref58} and large, nearly constant activations \citep{ref57} motivate this diagnostic but do not imply gradient opposition. Spectra of activations, training updates and residual Jacobians \citep{ref12, ref13, ref14} give complementary descriptions. Jacobian attribution \citep{ref11}, attribution patching \citep{ref34}, prompt-specific circuits \citep{ref36} and mediator interactions \citep{ref37} motivate checking a local derivative against finite, shared changes.

\subsection{From a response to a usable intervention}\label{sec:8.3}

ROME \citep{ref62} targets factual associations with a rank-one edit. MEMIT \citep{ref80} distributes batched updates across layers using a second moment of keys. AlphaEdit \citep{ref32} projects updates away from a protected key span, whereas CrispEdit \citep{ref71} uses low-curvature directions. FisherEdit \citep{ref72} studies the contribution of update regularization to sequential retention, and forward-only editing \citep{ref69} explores constraints without backpropagation. Fisher geometry can also describe representation steering \citep{ref67, ref73}. Our signed editor selects reads and writes jointly under a quadratic budget. Our batched editor is a regularized least-squares update. Its distinctive choices here are the supported metric, its behavior under refitting in scaled coordinates and the comparison to the signed objective. The ridge and low-variance proxies isolate mathematical differences with a common target construction. They do not implement the complete editing pipelines of the cited systems. A truncated task gradient provides a low-rank comparator. LoRA \citep{ref78} trains factors and can follow a different trajectory.

Measured collateral changes matter because editors can degrade general abilities \citep{ref30} and accumulate interference across successive updates \citep{ref31}. EasyEdit \citep{ref74} supports evaluation of alternative editing methods. The accompanying package exposes a narrower experiment in which the user supplies paired activations, signed gradients and a cost evaluator. This makes it possible to change the budget without changing the contrast. Table~\ref{tab:6} places the resulting procedure among approaches with different objectives and software scope.

The models and probes also limit comparison. Checkpoints at successive steps of a Pythia run \citep{ref59} share a trajectory. GPT-2 \citep{ref60} and SmolLM2 \citep{ref79} supply two additional model families. We use the 135M base checkpoint identified in the model card, distinct from the larger model emphasized in the SmolLM2 paper. Circuit analyses across training and scale \citep{ref35, ref38} highlight the distinction between repeated observations and independent replication. Our minimal pairs draw on BLiMP \citep{ref61} and factual editing prompts \citep{ref62}. The locally constructed counterfactual requests support a controlled comparison. Their rates should not be read as scores on the original CounterFact benchmark. Uncertainty from shared templates calls for clustered or crossed resampling \citep{ref64}. The interpretation of multiplicity corrections \citep{ref63} depends on the family of claims and their dependence.

\begin{table}[htbp]
\centering
\caption{Comparison with eleven related methods. The final four rows describe the included toolkit. Coordinates identify a transformation or working basis. Safeguard describes a mechanism, without implying a finite spectral bound. Code status records the evidence available for each project. An unverified entry leaves availability open.}
\label{tab:6}
\footnotesize\setlength{\tabcolsep}{3pt}
\begin{tabularx}{\linewidth}{@{}*{6}{>{\raggedright\arraybackslash}X}@{}}
\toprule
Method & Principle & Coordinates & Safeguard & Use & Code \\
\midrule
ROME & Rank-one fit & Key metric & Second moment & Fact edit & Repository \\
MEMIT & Batch fit & Key metric & Second moment & Fact edit & Repository \\
AlphaEdit & Projection & Key span & Null constraint & Fact edit & Repository \\
CrispEdit & Curvature & K-FAC axes & Low curvature & Editing & Repository \\
Wang et al. & Balancing & SwiGLU scale & Balanced metric & Editing & Unverified \\
SVD-LLM & Truncation & Whitening & Data metric & Compression & Repository \\
DipSVD & Importance & Weighted axes & Channel weights & Compression & Author listing \\
SmoothQuant & Migration & Scaling & Range control & Quantization & Repository \\
AWQ & Salience & Scaling & Channel search & Quantization & Repository \\
QuaRot & Outlier control & Rotations & Range control & Quantization & Repository \\
EasyEdit & Framework & Editor specific & Editor specific & Editing & Repository \\
Safe-FSP & Paired pencil & Scale and order & Dual support & Sensitivity & Included \\
Direct & Signed SVD & Whitening & Dual support & Directed edit & Included \\
BatchEdit & Joint ridge & Key metric & Dual support & Fact edit & Included \\
Weighted SVD & Truncation & Joint moment & Task penalty & Compression & Included \\
\bottomrule
\end{tabularx}
\end{table}

\section{Discussion and conclusion}\label{sec:9}

The choice of a denominator changes what it means for a feature to be important. A large response at a fixed parameter norm can simply reflect a large activation on ordinary text. Pricing the output removes part of this effect. Pairing then asks how much of the resulting response distinguishes two contexts. The support test addresses a complementary failure in which a small measured denominator rewards a direction that calibration barely observed.

The estimators answer different operational questions. For a local sensitivity audit, a supported mode identifies a high-response input under a declared write distribution. A desired signed change calls for a coherent mean gradient and a choice of rank. Fitting specified residual targets requires a further choice of target construction. For a compression decision we would specify an acceptable general-text loss first, compare equal-size factors on held-out contexts and retain the uncompressed model if none meets that limit. Optimizing a local metric alone does not set that limit.

Table~\ref{tab:7} separates five decisions and their failure criteria. In particular, testing a parameterization on exactly the same prompts makes a stringent diagnostic for refitting. Transfer requires new prompts.

\begin{table}[htbp]
\centering
\caption{Practitioner decision matrix. Start with calibration shrinkage 0.15 and task weight 0.05 for supported fitting and editing. For compression the two numbers are standardized mixing weights. These are starting points for validation on a separate sample.}
\label{tab:7}
\footnotesize\setlength{\tabcolsep}{3pt}
\begin{tabularx}{\linewidth}{@{}*{5}{>{\raggedright\arraybackslash}X}@{}}
\toprule
Goal & Rule & Starting point & Check & Limit \\
\midrule
Attribution & Budget audit and Safe-FSP & One mode, paired prompts & RMS at matched KL & Large RMS need not change accuracy \\
Steering & Direct & Rank 1, then 4 & Signed gain and collateral cost & Refit the dose for each sign \\
Fact edits & BatchEdit & Penalty 1, small batches & Conditional transfer and PPL & Avoid selecting on training hits \\
Compression & Weighted SVD & Compare 0 and 0.05 & Margin, accuracy and blind PPL & Refit moments after input drift \\
Gauge test & Transport diagnostic & Span 30 plus permutation & Angle and output error & Check tied modes as subspaces \\
\bottomrule
\end{tabularx}
\end{table}

Training-scale generalization remains unresolved. The largest checkpoint has 135 million parameters, the background texts cover a restricted genre range, and the supply of independent trajectories is small. The matched KL panel is deliberately disjoint from the evaluation documents but contains only four passages. Estimation variability on those passages and selection of template families are potential sources of instability. Isolation of a low-rank update on one projection is also a narrow model of knowledge editing. The tests do not address persistent memory, multi-hop reasoning, sequential edits, or removal of information from a model.

The empirical distinction is sharpest on SmolLM2. The leading mode exceeded DiffPC in all 18 eligible checkpoint-task comparisons across the model panel at the central KL budget, yet its response on SmolLM2 facts was smaller than that of the historical estimator. A supported editor can commute with a function-preserving transformation to numerical precision and still generalize poorly to a paraphrase. Likewise a reconstruction guarantee at a prescribed rank can coexist with a large language-modeling cost. Reporting the intervention, its calibration population and its out-of-sample consequences together makes these outcomes interpretable.

\subsection{Reproducibility}\label{sec:reproduction}

The accompanying materials include the NumPy implementation, the installable fsp-toolkit 2.2.0 distribution, the prompt panels, trial arrays and offline replay scripts. The numerical supplement preserves failures and excluded cells. The reversal arrays retain family and direction summaries. The intervention arrays retain original margins, out-of-fold changes, document lengths and root histories. Replay checks the transformation from those observations to the reported statistics. Full model evaluations require the separately obtained checkpoints and background windows. We provide the selection manifest and hashes. No checkpoint or natural-text collection is redistributed.

\clearpage
\appendix
\renewcommand{\thesubsubsection}{\thesubsection B}
\section{Proofs and counterexamples}\label{sec:A}

\subsection{Proof of Theorem~\ref{thm:1}}\label{sec:A.1}
\begin{proof}
A componentwise nonlinearity commutes with permutations. In a gated block, the permutation acts on both branches and the positive diagonal acts on the linear branch, giving

\begin{equation}\label{eq:gate}
\operatorname{SiLU}(P U_gx)\odot(PD U_ax)
=PD\big(\operatorname{SiLU}(U_gx)\odot U_ax\big).
\end{equation}

Therefore \(h'=Gh\) and \((W+\Delta W)G^{-1}Gh=(W+\Delta W)h\). The identity holds at every position. It also holds successively across affected layers if each update is transported in the corresponding local coordinates. The rest of the network sees the same residual contributions, so \(g_i'=g_i\), \(A_p'=A_pG^\top\) and \(S'=GSG^\top\). Both second moments transform by this congruence. For any matrix \(M\) of the appropriate size,

\begin{equation}\label{eq:diagonal}
\operatorname{diag}(GMG^\top)=PD\operatorname{diag}(M)DP^\top,
\end{equation}

where the operator on a square matrix keeps its diagonal. Each channel's two diagonal energies multiply by the same positive squared scale and then move to the same new index. The zero-denominator convention and the support ratio therefore commute with the transformation. Restrict the following identities to the retained indices after relabeling. We have \(B'=GBG^\top\) and

\begin{equation}\label{eq:residual}
(S'-\lambda B')G^{-\top}u=G(S-\lambda B)u .
\end{equation}

The transformation is invertible and preserves the metric inner product, proving the spectral assertion. If the mean signed response is nonzero, \(\overline{A}'G^{-\top}u=\overline{A} u\) also gives the transported write in Theorem~\ref{thm:4}. Rescaling the input mode with the opposite sign reverses its output direction as well. A numerical eigensolver can select unrelated bases within a repeated eigenspace.

For the frequency construction, assume four divides the channel count and put \(a=m/2-1\). Since \(a^2-1=m(m/4-1)\), multiplication by \(a\) is an involution modulo \(m\). With zero-based indices, define \(w_k(j)=\sqrt{2/m}\cos(2\pi kj/m)\) and \((P_a u)_j=u_{aj\bmod m}\). Thus \(P_aw_1=w_a\) and \(P_aw_a=w_1\). The cosine vectors are distinct for the stated widths. A fixed amplitude and common output write exchange the two effects. Strict order reverses and a tie remains a tie.

For a uniformly random permutation, \(Q=\mathbb E_P[Puu^\top P^\top]\) has a common diagonal entry and a common off-diagonal entry. Since \(Qe=0\) and \(\operatorname{tr}(Q)=1\), we obtain \(Q=(I-ee^\top)/(m-1)\). Taking the trace against \(S\) proves the expectation. A vector fixed by every transposition has equal coordinates, as required.
\end{proof}

\subsection{Proof of Theorem~\ref{thm:2}}\label{sec:A.2}
\begin{proof}
For each pair, the derivative in the direction \(vu^\top\) is \(v^\top A_p u\). Integrating its square over the write yields \(u^\top A_p^\top A_pu/d\). A common parameter amplitude multiplies the result by a constant. A common local output energy multiplies it by a constant divided by \(c(u)\). Hence

\begin{equation}\label{eq:harmonic}
\frac{\rho_F^2}{\rho_C^2}
=\frac{\mathbb E_{\mathcal U}s/\mathbb E_{\mathcal U}[s/c]}
{\mathbb E_{\mathcal I}s/\mathbb E_{\mathcal I}[s/c]}
=\frac{c_*(\mathcal U)}{c_*(\mathcal I)} .
\end{equation}

Multiplying by positive denominators gives both implications. If sampling a fold \(f\) first, with amplitudes \(a_f\) and \(b_f/\sqrt{c_f(u)}\), substitute \(s'=a_f^2s_f\) and \(c'=a_f^2c_f/b_f^2\) and average over folds and directions. This pools squared responses before taking roots.

Expanding \((\overline{g}_p\pm\Delta g_p/2)(\overline{h}_p\pm\Delta h_p/2)^\top\) and averaging cancels the mixed terms. Write \(S_\Delta\) for the task moment retaining only the difference term. Then

\begin{equation}\label{eq:approximate}
S_\Delta=\frac{1}{16nd}\sum_p\|\Delta g_p\|_2^2\,\Delta h_p\Delta h_p^\top .
\end{equation}

The reverse triangle inequality on the stacked pair responses bounds the approximation error,

\begin{equation}\label{eq:reverse-triangle}
\left|\sqrt{t^\top St}-\sqrt{t^\top S_\Delta t}\right|
\leq\left(\frac1{nd}\sum_p
\|\overline{g}_p\|_2^2(\overline{h}_p^\top t)^2\right)^{1/2}.
\end{equation}

This gives an explicit condition under which common activations matter little. Comparing the leading modes also requires an eigengap. Even in the opposite-gradient limit, nonuniform gradient norms reweight the activation differences.

Set \(a_i=(t^\top h_i)g_i\) and \(w_i=(t^\top h_i)^2\). By the parallelogram identity and equal weighting of pair members,

\begin{equation}\label{eq:contrast}
\begin{aligned}
L_2^2&=L_1^2-\frac{\mathbb E\|a_{p1}-a_{p2}\|_2^2}{4d},\\
\frac{L_1^2}{T^2}
&=\frac{\mathbb E\|g_i\|_2^2}{d}
+\frac{\operatorname{Cov}(\|g_i\|_2^2,w_i)}{d\,\mathbb E w_i}.
\end{aligned}
\end{equation}

Thus \(0\leq L_2/L_1\leq1\) for either family with positive \(L_1\), although the ratio of the two pairing factors can exceed one. Inserting \(C_0,T,L_1\) by multiplication and division proves the four-factor identity.

\textbf{A two-channel example.} Set the calibration and evaluation moments equal to \(\operatorname{diag}(4,1)\) and \(S=\operatorname{diag}(a,1)\) for \(0<a<4\). Take opposite gradients of norm \(\sqrt d\), a common activation \((\sqrt{4-a},0)^\top\) and half-differences \((\pm\sqrt a,\pm1)^\top\) with independent balanced signs. These choices realize the moments exactly. Take the first coordinate as candidate and the uniform circle as reference. The substitution \(x=\tan\theta\) in a quadrant gives \(\mathbb E[1/(4\cos^2\theta+\sin^2\theta)]=1/2\). The coordinate contributions to \(\mathbb E[s/c]\) are \(a/6\) and \(1/3\), so

\begin{equation}\label{eq:example}
\rho_F^2=\frac{2a}{a+1},\qquad
\rho_C^2=\frac{3a}{2a+4}.
\end{equation}

Strict reversal occurs exactly for \(1<a<4\). For \(a=2\), the direction-matched squared ratio is \(3/4\), whereas matching the family average yields \(5/6\).
\end{proof}

\subsection{Proof of Theorem~\ref{thm:3}}\label{sec:A.3}
\begin{proof}
Let \(b_i=u^\top h_i\) and let \(f_p(x)\) be the paired margin change after adding \(x b_i v\) to each local output. Then \(f_p(0)=0\) and \(a_p=f'_p(0)=v^\top A_pu\). Put \(m_k=(|b_{p1}|^k+|b_{p2}|^k)/2\). The first three derivatives along the segment are bounded by \(G_km_k\) for the respective orders \(k\). For the even and odd parts \(e_p=(f_p(\alpha)+f_p(-\alpha))/2\) and \(o_p=(f_p(\alpha)-f_p(-\alpha))/2\), Taylor's theorem gives

\begin{equation}\label{eq:remainder}
|e_p|\leq G_2\alpha^2m_2/2,\qquad
|o_p-\alpha a_p|\leq G_3|\alpha|^3m_3/6 .
\end{equation}

The mean value bound gives \(|o_p|+|\alpha a_p|\leq2|\alpha|G_1m_1\). The sign-averaged square is \(e_p^2+o_p^2\). Its distance from \(\alpha^2a_p^2\) is at most

\begin{equation}\label{eq:symmetric}
\alpha^4\left(G_2^2m_2^2/4+G_1G_3m_1m_3/3\right).
\end{equation}

The power-mean inequality gives \(m_2^2\leq m_4\) and \(m_1m_3\leq m_4\). Averaging over pairs and the same write distribution proves the claim. For direction-dependent amplitudes, keep the fourth power of the amplitude inside the expectation. For a shared weight edit, stack the per-position activations and replace each \(|b_i|\) by the norm of the joint perturbation before applying the same inequalities.

The Hessian bound alone is insufficient. For \(f(x)=x+x|x|^{1+\delta}\) with \(0<\delta<1\), the second derivative is continuous and bounded near zero. Yet the symmetric square exceeds \(\alpha^2\) by \(2|\alpha|^{3+\delta}+|\alpha|^{4+2\delta}\). A fourth-order remainder requires additional regularity.
\end{proof}

\subsection{Proof of Theorem~\ref{thm:4} and the finite-budget relation}\label{sec:A.4}
\begin{proof}
Whiten by \(B^{1/2}\) and set \(Z=B^{1/2}U_r\). The constraint becomes \(Z^\top Z=I_r\). In an orthonormal eigenbasis \(q_j\) of \(B^{-1/2}SB^{-1/2}\) the objective is \(\sum_j\lambda_j w_j\), where \(w_j=\|Z^\top q_j\|_2^2\) belongs to \([0,1]\) and \(\sum_j w_j=r\). Placing unit weight on the first \(r\) coordinates attains the upper bound. A gap \(\lambda_r>\lambda_{r+1}\) forces that subspace. At a tie the corresponding part of the maximizing subspace can rotate.

The regularized cost of \(E=\sum_j a_jv_ju_j^\top\) with metric-orthonormal reads and unit writes is \(\operatorname{tr}(EBE^\top)=\sum_j a_j^2\). For independent, mean-zero isotropic writes the cross terms of the expected squared derivative vanish. Thus equal allocation of a total cost \(\epsilon^2\) gives at most \(\epsilon^2\sum_{j\leq r}\lambda_j/r\). Free allocation yields at most \(\epsilon^2\lambda_1\), attained by the leading mode. For a fixed covector the linear signed objective is \(v^\top\overline{A} u\), which gives the stated maximizer by Cauchy--Schwarz. Simultaneous alignment is valid for the sum of the signed means at fixed nonnegative amplitudes because the metric cost does not couple the writes. The quadratic optimum for random writes and the signed optimum conditional on the reads are distinct.

For the finite-budget relation, write \(z\) for baseline logits and \(\Delta z\) for their change at one prefix. The KL divergence is the log-sum-exp increment minus \(p^\top\Delta z\). Its Hessian at zero is \(\operatorname{diag}(p)-pp^\top\), where the diagonal operator now acts on a vector. Substituting \(\Delta z=aJ+O(a^2)\) and averaging gives Section~\ref{sec:4.2}. For a positive Fisher coefficient, \(K'(a)=a\mathcal I_E+O(a^2)>0\) on a sufficiently short positive segment. Local inversion yields the stated root expansion. A constant shift of all logits lies in the Fisher null space and illustrates why the conclusion requires a positive coefficient. The derivation conditions on observed prefixes. A free-running sequence divergence would instead integrate over generated histories.
\end{proof}

\subsubsection{Proof of Theorem~\ref{thm:4B}}\label{sec:A.4B}
\begin{proof}
For the directed problem substitute \(X=EB^{1/2}\). Its rank equals that of \(E\), its Frobenius norm equals the budget norm and the objective is \(\langle Z,X\rangle_F\). Let \(P_X\) be the orthogonal projector on the column space of \(X\). Then

\begin{equation}\label{eq:optimum}
\langle Z,X\rangle_F=\langle P_X Z,X\rangle_F
\leq\epsilon\|P_XZ\|_F\leq\epsilon\|[Z]_r\|_F .
\end{equation}

The last inequality follows by maximizing \(\operatorname{tr}(P_XZZ^\top)\) as in Appendix~\ref{sec:A.4}. Equality requires a maximizing projector and positive proportionality of \(X\) to \(P_XZ\), with norm \(\epsilon\). This yields the stated update and characterizes all maximizers. A gap fixes the projector at the cutoff. If all nonzero singular directions fit, every maximizing projector gives \(P_XZ=Z\). Otherwise, rotating a tied positive direction across the boundary changes the solution. These statements concern the matrix, even when its factors have several representations.

For the batch problem, put \(N=HH^\top+\lambda B\). The normal equation \(EN=\Delta Y H^\top\) yields the claimed solution. Moving from it by any matrix \(T\) raises the loss by \(\operatorname{tr}(TNT^\top)\), strictly positive for \(T\ne0\). The update has rank at most \(K\). A solve of dimension \(K\) after applications of \(B^{-1}\) is also possible,

\begin{equation}\label{eq:dual}
E_*=\Delta Y(\lambda I_K+H^\top B^{-1}H)^{-1}H^\top B^{-1}.
\end{equation}

Right multiplication by \(N\) verifies this identity without assuming \(H\) has full rank. The batch penalty and fitted displacements are unchanged because \(B'=GBG^\top\) and \(H'=GH\). The normal matrix transforms as \(N'=GNG^\top\), giving \(E_*'=E_*G^{-1}\) directly.

Likewise \(\overline{A}'=\overline{A}G^\top\) preserves the directed objective for \(E'=EG^{-1}\). The action is a bijection of feasible sets. More explicitly, \(R=(B')^{-1/2}GB^{1/2}\) satisfies \(RR^\top=I\) and \(Z'=ZR^\top\). A consistent truncation obeys \([Z']_r=[Z]_rR^\top\). Since \(R^\top(B')^{-1/2}=B^{-1/2}G^{-1}\), the normalized update has the claimed transport. The identity for the two input operators follows by expanding the centered sum. Exact transport is a statement in real arithmetic. A hard support threshold close to a measured ratio or a near tie at the truncation boundary can magnify rounding error.

An isotropic ridge in the original channel basis transforms to a multiple of \(GG^\top\), which generally differs from adding the original ridge again. A fixed second-moment regularizer can itself transform correctly. The exact constraint \(EC^\top=0\) also transports. If \(C\) has full column rank its only feasible update is zero, irrespective of the nominal number of rows. A Euclidean projection onto \emph{low}-variance eigenvectors of a recalculated moment need not transport. These distinctions matter when interpreting the simplified baselines.

The Euclidean proxy has a particular one-step factorization. Write \(J=H^\top H\) and let \(A_0=[J(J+\delta I)]^{-1/2}H^\top\) for \(\delta>0\), taking the inverse square root only on the range of \(J\). Set \(E=VA_0\) with \(V\) initialized to zero. One unit gradient step on \(\|VA_0H-\Delta Y\|_F^2/2\) gives \(V=\Delta Y H^\top A_0^\top\). Diagonalizing \(J\) and using \(\ker J=\ker H\) gives

\begin{equation}\label{eq:euclidean}
VA_0=\Delta Y(J+\delta I)^{-1}H^\top.
\end{equation}

This equivalence uses a data-dependent initial factor. A generic randomly initialized adapter need not follow this direction.
\end{proof}

\subsection{Proof of Proposition~\ref{prop:5}}\label{sec:A.5}
\begin{proof}
Test the naive quotient on the coordinate vector \(e_j\). Its denominator is \((1+\delta)c_j\), proving the lower bound. In contrast, a one-row calibration matrix with all entries equal to one has rank one but diagonal moment \(I\). Then \(B_0\succeq\delta I\), which bounds the quotient for bounded \(S\). Small sample count and extremely small per-channel support are different failure modes.

On the retained support define \(D_0=\gamma D_C+\beta D_T\). Since \(B\succeq D_0\succ0\), the largest generalized eigenvalue is bounded by the trace of \(D_0^{-1/2}SD_0^{-1/2}\). Jensen's inequality on the two signed terms gives

\begin{equation}\label{eq:gradient}
S_{jj}=\frac1{nd}\sum_p\|A_p e_j\|_2^2
\leq \frac{G_1^2}{2nd}\sum_{p,a}h_{pa,j}^2
=\frac{G_1^2}{d}t_j .
\end{equation}

A coordinate with zero task energy contributes zero. Otherwise the support condition gives \(c_j\geq t_j\tau/(1-\tau)\). Substitution into the trace bound proves the ceiling. The term proportional to \(\beta\) remains even as the support cutoff tends to zero. A large quotient can coexist with small finite KL if the corresponding write reaches a direction to which the predictive head is insensitive.
\end{proof}

\subsection{Reduced solve, residuals and protected rank}\label{sec:A.6}

Since \(A_p=G_p^\top H_p/2\), the blocks of Algorithm~\ref{alg:1} satisfy \(F^\top F=S\). For \(X=B^{-1}F^\top\) and a positive unit eigenpair \(FXq=\lambda q\), the vector \(u=Xq/\sqrt{\lambda}\) satisfies both \(Su=\lambda Bu\) and \(u^\top Bu=1\). A dense Cholesky factorization of the standardized metric gives the same positive eigenvalues by a whitened singular-value decomposition. When the calibration sample is short, write \(Z_C=\sqrt{(1-\gamma)/L}\,C\). Multiplication by \(D_0+Z_C^\top Z_C\) verifies the alternative inverse action

\begin{equation}\label{eq:woodbury}
B^{-1}=D_0^{-1}
-D_0^{-1}Z_C^\top(I+Z_CD_0^{-1}Z_C^\top)^{-1}Z_CD_0^{-1}.
\end{equation}

Implementations use linear solves. For a positive mode, the original relative residual is \(\|Su-\lambda Bu\|_2/\|Su\|_2\) on the retained support. In the standardized residual both vectors are premultiplied by the inverse square root of the diagonal of \(B\). The second residual is invariant to positive rescaling in exact arithmetic. The original Euclidean residual can magnify error on a heavily rescaled coordinate.

For compression, let \(R\) span the selected directions with \(R^\top C_w R=I_r\). For invertible \(L\) we have \(P_r=L^\top R R^\top L\). Thus \(YP_r L^{-1}=W C_w R R^\top\). Put \(D_w=W-W C_w R R^\top\). The columns of \(Q\) are leading eigenvectors of \(D_w C_w D_w^\top\). The matrix

\begin{equation}\label{eq:protected-factor}
\widehat W=W C_w R R^\top+QQ^\top D_w
\end{equation}

agrees with the split construction in Section~\ref{sec:4.3}. The second term minimizes the residual whitened Frobenius error for rank at most \(K-r\) by singular-value truncation. Since \(D_w C_w R=0\), both the protected image and the total rank bound follow. This expression remains valid for positive semidefinite \(C_w\) when the selected span has a positive-definite restricted moment. In that case whiten only on the range. The guarantee concerns a split rank budget. Allowing the residual to reuse the protected output span can define a larger feasible set. The two factors use \(K(d+m)\) scalar parameters even if their product has smaller algebraic rank.

\subsection{What does protection cost at fixed rank?}\label{sec:A.7}

There is a deterministic ceiling on the price paid in background reconstruction. Let \(\sigma_j(Z)\) be the singular values of a matrix in nonincreasing order, padded by zeros. Let \(E_r\) be the squared whitened reconstruction error with \(r\) protected directions and total rank budget \(K\). Then

\begin{equation}\label{eq:bound}
E_r=\sum_{j>K-r}\sigma_j^2\big(Y(I-P_r)\big),\qquad
0\leq E_r-E_0\leq\sum_{j=K-r+1}^{K}\sigma_j^2(Y).
\end{equation}

The identity follows by subtracting the two terms of the split reconstruction from \(Y\). The lower bound follows from optimality of unconstrained truncation. For the upper bound, \(Y(I-P_r)Y^\top\preceq YY^\top\) implies the ordered squared singular values cannot increase. Apply this to the residual tail and subtract the unconstrained tail. If the protected span consists of \(r\) right singular vectors among the leading \(K\), the lower bound is attained. Conversely, in the limit of protected directions with vanishing singular values outside the leading \(K\), the added error can approach the upper bound.

This comparison locates the cost near the truncation threshold. Protecting a low-energy direction need not be cheap when the singular values displaced at that threshold are large. The bound concerns a single layer and its calibration distribution. Whether the extra reconstruction error reduces accuracy depends on downstream sensitivity, and the protected span can itself have weak out-of-sample task relevance.

\subsection{Weighted reconstruction, coordinate transport and budget}\label{sec:A.8}

The mixed objective is \(\|(W-X)M^{1/2}\|_F^2\). Write \(Y=WM^{1/2}\). For any candidate with column projector \(P_X\) of rank at most \(K\), orthogonality gives

\begin{equation}\label{eq:projection}
\|Y-XM^{1/2}\|_F^2=\|(I-P_X)Y\|_F^2+\|P_XY-XM^{1/2}\|_F^2.
\end{equation}

Minimizing the first term retains a leading left singular subspace of \(Y\) \citep{ref81}. The choice \(X=QQ^\top W\) attains that minimum and sets the second term to zero. This proves the tail formula even for singular \(M\), in which case the objective only identifies the action on the range of \(M\). With invertible \(M\), the truncated formula follows by right multiplication. A gap fixes the output projector. At a positive tie use the same projector on the common matrix \(WMW^\top\) in both gauges. This rule preserves transport even when the inverse square root is undefined.

For a raw trace counterexample take \(\Sigma_C=\operatorname{diag}(1,2)\), \(S=\operatorname{diag}(2,1)\) and \(G=\operatorname{diag}(2,1)\). The ratio of traces changes from one to \(6/9\), whereas the two standardized sums in Section~\ref{sec:4.4} remain equal. This normalization is specific to channel scaling and permutation. Changing the task or its logit units can still change the weighted approximation.

For \(0\leq a<b\), let \(C_a=\mathcal L_{\Sigma_C}(X_a)\) and \(T_a=\mathcal L_S(X_a)\), with analogous notation for \(b\). Testing each minimizer in the other objective gives

\begin{equation}\label{eq:tradeoff}
a(T_a-T_b)\leq C_b-C_a\leq b(T_a-T_b).
\end{equation}

Consequently \(T_b\leq T_a\) and \(C_b\geq C_a\). Either can stay constant. The inequality quantifies the exchange in the training proxy even when no test decisions change. Hard protection is appropriate when the action on a specified span must agree exactly. Soft weighting permits errors in that span in exchange for flexibility elsewhere.

A dense pair of factors with shapes \(d\times K\) and \(K\times m\) has \(K(d+m)\) parameters and the same number of multiply-accumulates per token. For the output projector these factors are \(Q\) and \(Q^\top W\). Weight-only SVD, activation whitening, split protection and mixed weighting all have this budget at the same stored rank. Summing over layers gives the same equality for an identical rank schedule. A bias left in place adds the same storage and work. The count excludes factor estimation and gives no timing guarantee.

\section{Controlled gated network}\label{sec:B}

An earlier control transferred a six-layer Pythia-14M model to an affine gated architecture with RMS normalization. Its agreement test used 256 held-out prompts across 4 folds. The adapted network achieved 87.5\% accuracy. Its maximum output difference in the archived scaling check was 3.02e-14. Distillation changes the model. This experiment illustrates the symmetry on a constructed network and contributes no observations to the native checkpoint counts, signed ranks or compression comparisons.
\clearpage
\bibliographystyle{unsrtnat}
\bibliography{references}
\end{document}